\PassOptionsToPackage{table,dvipsnames}{xcolor}
\documentclass[manuscript, screen]{acmart}
\usepackage[utf8]{inputenc}
\usepackage[T1]{fontenc}
\usepackage{booktabs}
\usepackage{makecell}
\usepackage{pdflscape}
\usepackage{pdfpages}
\usepackage{enumitem}  
\usepackage{longtable}
\usepackage{float}
\usepackage{subcaption}  
\setcitestyle{square}
\usepackage{afterpage}  
\usepackage{multirow}  
\usepackage[table, dvipsnames]{xcolor}  
\usepackage{xpatch}  
\usepackage{tabu}  
\usepackage{hhline}  
\usepackage{fancyhdr}  
\usepackage{breakcites}  
\AtBeginDocument{%
  }

\setcopyright{none}
\copyrightyear{2026}
\acmYear{2026}
\acmJournal{CSUR}

\begin{document}


\title[Explainable AI for Scientific Discovery]{Explainable AI for Scientific Discovery}
\author{Susana Nunes}
\email{scnunes@ciencias.ulisboa.pt}
\orcid{0000-0002-0160-5875} 
\author{Catia Pesquita}
\orcid{0000-0002-1847-9393}
\email{clpesquita@ciencias.ulisboa.pt}
\affiliation{%
  \institution{LASIGE, Faculdade de Ciências da Universidade de Lisboa}
  \city{Lisbon}
  \country{Portugal}
}

\renewcommand{\shortauthors}{Nunes and Pesquita}



\begin{abstract}
  Artificial intelligence is used across the natural sciences, yet discovery demands more than accurate prediction: it calls for explanations that expose mechanisms and guide what to test next. This survey reviews 110 studies (2021--2025) and introduces a two-dimensional taxonomy linking four discovery goals (hypothesis generation, validation, candidate prioritization, and experimental design) with three methodological families distinguished by how they use scientific knowledge. The synthesis reveals an emphasis on hypothesis generation and attribution-based methods, with little work on interpretable experimental design or prospective validation of explanations. The taxonomy exposes methodological gaps and provides a framework for analyzing AI-driven discovery systems.
\end{abstract}




\maketitle

\section{Introduction}




Scientific discovery increasingly relies on AI for tasks ranging from predicting molecular properties and identifying candidate genes to recovering governing physical equations~\citep{wang2023scientific}. A prediction, however, is only a starting point. Before acting on a model's output, a scientist needs to see how it was reached, weigh it against what is already known, and judge what it implies for the next experiment. Inquiry turns on generating mechanistic hypotheses, validating them against prior knowledge, prioritizing candidates for experiment, and designing experiments that separate competing theories; these tasks demand not merely accurate models but \emph{interpretable} ones, whose outputs a scientist can scrutinize, question, and use to refine theory.

Explainable AI (XAI) responds to this need with methods that make model behavior intelligible to humans. However, the dominant framing of XAI centers on trust, accountability, and regulatory compliance, objectives shaped largely by clinical decision support and other high-stakes prediction settings~\citep{arrieta2020explainable, guidotti2018survey, tjoa2021survey, jimenezluna2020drug}. There, an explanation serves mainly to convince a clinician or a regulator that a prediction is reasonable, although it can also support debugging, contestability, and communication. Important as these objectives are, they ask less of an explanation than discovery does: a trust-oriented explanation aims to justify a prediction, whereas discovery needs explanations that expose mechanism and support causal reasoning. A model may predict that a drug developed for diabetes could be effective against a particular cancer, but without identifying \emph{which} biological pathways connect the drug's mechanism of action to the tumor phenotype, the prediction yields no actionable scientific insight; a model in computational chemistry may flag a candidate molecule as highly catalytic without indicating \emph{which} structural or electronic features are responsible. In each case, the model reports \emph{what} may happen, not \emph{why} or \emph{through what mechanism}. We therefore argue for a shift in perspective: from explanations aimed primarily at building trust toward explanations that serve as methodological components of the scientific discovery process itself~\citep{duran2021dissecting}, explanations that remain useful in clinical and applied contexts but whose purpose extends to supporting hypothesis generation, mechanistic reasoning, and experimental design.

A central challenge driving this shift is the nature of scientific knowledge itself. Across much of the natural sciences, knowledge cannot be reduced to mathematical formulas or flat feature vectors. Gene regulatory networks, protein-protein interaction cascades, metabolic pathways, and ecological food webs are inherently relational and hierarchical; the links among a drug, its molecular targets, the pathways it modulates, and the disease phenotype it affects cannot be captured by a single equation, but require structured representations that encode entities, typed relationships, constraints, and ontological hierarchies. Knowledge graphs (KGs), biomedical ontologies, and neuro-symbolic architectures have become central to computational science for this reason: they represent complex relational knowledge in a form a machine can process~\citep{hogan2021knowledge, daquin2024role}. But that same structural complexity strains standard XAI. Techniques designed for tabular data, images, or text are often poorly suited to producing explanations that respect the relational and mechanistic structure of scientific knowledge. What scientific discovery needs, then, is XAI that is not only model-transparent but \emph{knowledge-grounded}: able to state mechanistic relationships, stay traceable to curated domain knowledge, and take part in scientific reasoning~\citep{lecue2020role}.

Interest in XAI for scientific research is growing, but to our knowledge no survey has jointly organized this literature by its role in the scientific discovery cycle and by how it uses structured domain knowledge. General XAI surveys establish taxonomies of methods and concepts~\citep{arrieta2020explainable, guidotti2018survey, poeta2025concept, hanif2026survey}; domain-specific reviews address explainability in clinical decision support~\citep{tjoa2021survey}, financial forecasting~\citep{arsenault2025survey}, and AI-driven scientific research more broadly~\citep{wang2023scientific}; and surveys of knowledge graph methods~\citep{hogan2021knowledge} cover representation and reasoning without focusing on the role of KGs in generating scientific explanations. Closer to our topic, \citet{roscher2020explainable} reviewed explainable machine learning for scientific insights and discoveries around the notions of transparency, interpretability, and explainability, and \citet{allen2024interpretable} examined interpretable machine learning for discovery from a statistical perspective; knowledge-graph-based explainable AI~\citep{rajabi2024knowledge} and methods for scientific hypothesis generation and validation~\citep{kulkarni2025scientific} have also been surveyed. The closest recent work is the review by \citet{yu2025empowering}, which organizes explainable small domain-specific models and large language models for scientific discovery by their level of knowledge incorporation (knowledge-agnostic, -based, -infused, and -verified); that axis parallels our structured-knowledge dimension, but their review is confined to language-model and domain-specific-model paradigms and does not map methods onto the stages of the discovery cycle.

Table~\ref{tab:related_surveys} positions our survey against representative surveys from these neighboring areas. Other closely related surveys cover method families that recur in scientific discovery: symbolic regression for interpretable model discovery~\citep{makke2024interpretable}, scientific knowledge graphs~\citep{ding2026bridging}, and self-driving laboratories and autonomous experimentation~\citep{tobias2025autonomous}; broader efforts survey AI for science as a whole~\citep{wang2023scientific} or the evaluation of explanations~\citep{nauta2023anecdotal}. Each is organized by method, application domain, or evaluation practice. None organizes the literature by the discovery action an explanation serves, or jointly by that action and by how methods use structured domain knowledge, the two axes that define this survey; ours is the only row in Table~\ref{tab:related_surveys} with full coverage of both.

\begin{table*}[t]
\centering
\caption{Positioning of this survey relative to representative surveys in explainable AI, knowledge graphs, and AI for scientific discovery. $\bullet$ denotes a topic the survey covers in depth, $\circ$ partial or incidental coverage, and a blank cell that it is not addressed. Only this survey organizes the literature jointly by role in the scientific discovery cycle and by how methods use structured domain knowledge (the Discovery-cycle role and Structured-knowledge axis columns).}
\label{tab:related_surveys}
\scriptsize
\setlength{\tabcolsep}{4.5pt}
\renewcommand{\arraystretch}{1.25}
\begin{tabular}{@{}p{2.5cm}p{3.4cm}ccccccc@{}}
\toprule
\textbf{Survey} & \textbf{Primary focus} &
\rotatebox{90}{XAI / interpretability} &
\rotatebox{90}{KG / ontology} &
\rotatebox{90}{Mechanistic / symbolic / causal} &
\rotatebox{90}{Natural-science discovery} &
\rotatebox{90}{Discovery-cycle role} &
\rotatebox{90}{Structured-knowledge axis} &
\rotatebox{90}{Exp.\ design / autonomous labs} \\
\midrule
Guidotti et al.\newline\textit{CSUR 2018}~\citep{guidotti2018survey} & Methods for explaining black-box models & $\bullet$ & & & & & & \\
Arrieta et al.\newline\textit{Inf. Fusion 2020}~\citep{arrieta2020explainable} & XAI concepts, taxonomies, challenges & $\bullet$ & & & & & & \\
Roscher et al.\newline\textit{IEEE Access 2020}~\citep{roscher2020explainable} & Explainable machine learning for scientific insights & $\bullet$ & & $\circ$ & $\bullet$ & & $\circ$ & \\
Tjoa \& Guan\newline\textit{IEEE TNNLS 2021}~\citep{tjoa2021survey} & XAI for medicine & $\bullet$ & & & $\circ$ & & & \\
Hogan et al.\newline\textit{CSUR 2021}~\citep{hogan2021knowledge} & Knowledge graphs (general) & & $\bullet$ & $\circ$ & & & & \\
Nauta et al.\newline\textit{CSUR 2023}~\citep{nauta2023anecdotal} & Evaluating explanations & $\bullet$ & & & & & & \\
Wang et al.\newline\textit{Nature 2023}~\citep{wang2023scientific} & AI for scientific discovery (broad) & $\circ$ & $\circ$ & $\circ$ & $\bullet$ & $\circ$ & & $\circ$ \\
Makke \& Chawla\newline\textit{Artif. Intell. Rev. 2024}~\citep{makke2024interpretable} & Symbolic regression for discovery & $\bullet$ & & $\bullet$ & $\bullet$ & $\circ$ & & \\
Arsenault et al.\newline\textit{CSUR 2025}~\citep{arsenault2025survey} & XAI in financial time series & $\bullet$ & & & & & & \\
Poeta et al.\newline\textit{CSUR 2025}~\citep{poeta2025concept} & Concept-based XAI & $\bullet$ & & & & & & \\
Tobias \& Wahab\newline\textit{R. Soc. Open Sci. 2025}~\citep{tobias2025autonomous} & Self-driving laboratories & & & $\circ$ & $\bullet$ & $\circ$ & & $\bullet$ \\
Yu et al.\newline\textit{Artif. Intell. Rev. 2025}~\citep{yu2025empowering} & Explainable domain-specific \& large language models for discovery & $\bullet$ & $\circ$ & $\circ$ & $\bullet$ & & $\bullet$ & $\circ$ \\
Ding et al.\newline\textit{Natl. Sci. Rev. 2026}~\citep{ding2026bridging} & Knowledge graphs in AI for science & $\circ$ & $\bullet$ & $\circ$ & $\bullet$ & $\circ$ & & \\
\midrule
\textbf{This survey} & \textbf{XAI across the scientific discovery cycle} & $\bullet$ & $\bullet$ & $\bullet$ & $\bullet$ & $\bullet$ & $\bullet$ & $\bullet$ \\
\bottomrule
\end{tabular}
\end{table*}

This leaves three questions open, which structure our review:

\begin{itemize}[leftmargin=3.2em]
  \item[\textbf{RQ1}] Which stages of the scientific discovery cycle does current XAI support, and where is most of the work concentrated?
  \item[\textbf{RQ2}] Which methodological families are used, and how does their use differ across stages?
  \item[\textbf{RQ3}] How does the way a method uses structured domain knowledge shape the kind of explanations it produces?
\end{itemize}

We address these questions through a structured, PRISMA-guided survey of 110 publications (2021--2025) that apply XAI techniques to scientific discovery in the natural sciences. We organize the corpus along two complementary axes: a \emph{goal-based taxonomy} that maps each work to its role in the scientific discovery cycle, namely Hypothesis Generation, Hypothesis Validation, Candidate Prioritization, or Experimental Design; and a \emph{methodological family classification} that distinguishes KG and Ontology-driven, Mechanistic and Structure-aware, and Data-driven and Attribution-based approaches by the main way in which scientific knowledge informs the explanation. Read together, these axes reveal not only which XAI methods exist, but how they map onto the epistemic structure of scientific inquiry.

In summary, this survey makes the following contributions:
\begin{itemize}
  \item A reframing of XAI for the natural sciences that treats explanation as a methodological component of scientific discovery, rather than solely as a vehicle for post hoc trust and justification.
  \item A goal-based taxonomy that situates XAI techniques within the four stages of the scientific discovery cycle.
  \item A methodological family classification that applies consistently across all four discovery goals.
  \item A synthesis of the 110 publications, identified through a systematic, multi-database search complemented by backward citation searching, with a quantitative overview of the corpus and an analysis of findings, limitations, and open challenges.
\end{itemize}

The remainder of this paper is organized as follows. Section~\ref{sec:background} provides the necessary background on scientific discovery workflows, XAI, and knowledge representations. Section~\ref{sec:methods} describes the search strategy, screening methodology, and categorization framework. Section~\ref{sec:results} presents the survey results: Section~\ref{sec:landscape} gives a quantitative overview of the literature, and Sections~\ref{sec:hypgen} through~\ref{sec:expdes} review each discovery goal in detail. Section~\ref{sec:discussion} synthesizes the findings, places recent developments within the taxonomy, outlines open challenges, and states the limitations of this review. Section~\ref{sec:conclusion} concludes the survey.

\section{Background}
\label{sec:background}




This section provides the background that the rest of the survey builds on. We first frame scientific discovery as an iterative cycle and the role AI plays within it (Section~\ref{sec:bg-discovery}), then review XAI and the predominance of trust-oriented objectives (Section~\ref{sec:bg-xai}), introduce the structured knowledge representations on which knowledge-grounded explanation depends (Section~\ref{sec:bg-kr}), and finally outline the properties of the natural sciences that make explainability especially demanding (Section~\ref{sec:bg-challenges}).

\subsection{Scientific Discovery Workflow}
\label{sec:bg-discovery}
Scientific discovery proceeds as an iterative cycle: observations and prior theory motivate hypotheses, hypotheses are tested against evidence, surviving candidates are prioritized for closer study, and experiments are designed to distinguish competing explanations, with each round refining the underlying theory. The natural sciences impose an additional constraint on this loop: a result is accepted not only because it predicts well, but because it coheres with established mechanisms and can be reconciled with curated domain knowledge.

AI increasingly participates in this cycle rather than merely serving it, helping to interpret data, propose candidate structures and relationships, and rank experiments across the life and physical sciences~\citep{gil2014amplify, wang2023scientific}; some have set fully autonomous scientific discovery as a long-term goal~\citep{kitano2021nobel}. This raises the bar for what a model produces: a prediction that a scientist cannot interrogate, trace to known mechanisms, or turn into a testable claim adds little to the cycle. The four discovery goals that organize this survey, namely Hypothesis Generation, Hypothesis Validation, Candidate Prioritization, and Experimental Design, mark the points in the cycle where explainability stops being optional.

\subsection{Explainable AI: From Trust to Discovery}
\label{sec:bg-xai}
Explainable AI encompasses methods that make a model's behavior intelligible to humans. The literature distinguishes three closely related notions that are often conflated~\citep{arrieta2020explainable}: \emph{transparency}, the degree to which a model is understandable by construction; \emph{interpretability}, the passive capacity of a model to be given meaning in human terms; and \emph{explainability}, the active process of producing an explanation as an interface between the model and a human. A first organizing axis follows from this: models that are transparent (or intrinsically interpretable), such as sparse linear models, decision rules, or symbolic expressions, are contrasted with opaque models whose decisions are explained \emph{post hoc} by auxiliary techniques~\citep{lipton2018mythos}. Among post hoc methods, model-agnostic feature attribution is dominant: local surrogate models~\citep{ribeiro2016why} and additive feature-importance methods grounded in cooperative game theory~\citep{lundberg2017unified} estimate how individual inputs contribute to a prediction, complemented by attention weights, gradient-based saliency, and example-based explanations. A second axis concerns the \emph{scope} of an explanation, which may be local (accounting for a single prediction) or global (characterizing the model as a whole)~\citep{arrieta2020explainable, guidotti2018survey}.


These methods have often been developed and evaluated in settings where explanations support trust, accountability, or the interpretation of individual predictions, and an explanation's quality is often judged by anecdotal or proxy criteria rather than by principled measures~\citep{tjoa2021survey, jimenezluna2020drug, nauta2023anecdotal}. Scientific discovery introduces additional requirements, making it important to distinguish three aspects of an explanation: its purpose within scientific inquiry, its representational form, and the evidence supporting its validity. An attribution map, a knowledge-graph path, or a symbolic equation may each provide scientifically meaningful interpretations, but their interpretability does not establish their correctness. In particular, the faithfulness of an explanation to the underlying model is distinct from the validity of the scientific claim it suggests. A faithful explanation of a predictive model need not identify a causal mechanism, just as a biologically plausible reasoning path need not constitute experimentally validated evidence of that mechanism~\citep{duran2021dissecting}.

A third organizing axis, after the distinction between transparent and post hoc models and the scope of an explanation, is less prominent in mainstream XAI but central to this survey: the \emph{source} of the information an explanation draws on. Data-driven explanations are derived purely from the model and its training data, expressing importance over raw features without reference to external knowledge. Knowledge-grounded explanations instead draw on structured domain knowledge, such as ontologies and knowledge graphs, so that an explanation can be stated in the domain's vocabulary rather than in terms of raw features. Our methodological family classification (Section~\ref{sec:methods}) is built on this source axis, distinguishing approaches by the main way in which scientific knowledge informs the explanation.

\subsection{Knowledge Representations for Scientific Reasoning}
\label{sec:bg-kr}
As noted in the Introduction, much scientific knowledge is relational and resists reduction to mathematical formulas or flat feature vectors. Two formalisms are widely used to capture it. An ontology specifies the concepts of a domain and the relations between them, organizing classes in a hierarchy from general to specific and expressing facts as (subject, relation, object) triples; the Gene Ontology, for example, provides a standardized vocabulary for gene function~\citep{ashburner2000gene}. A knowledge graph represents domain knowledge as a structured, multi-relational network of entities and relations~\citep{hogan2021knowledge}: its nodes are entities such as genes, drugs, and diseases, and its typed edges are the relations between them. When an ontology provides the semantic backbone, the graph inherits class hierarchies that link entities not directly connected in the data, and large biomedical knowledge graphs built this way integrate many sources to support tasks such as drug repurposing~\citep{himmelstein2017systematic}. Neuro-symbolic methods couple this symbolic structure with neural learning~\citep{garcez2019neural}.

Such representations matter for explainability in two ways. They align model predictions with established domain knowledge, and they give an explanation a vocabulary of its own: it can take the form of a relational path that connects a prediction to the mechanisms behind it. A predicted treatment, for instance, can be explained by tracing a path from the drug, through the gene it targets and the pathway that gene takes part in, to the disease phenotype~\citep{lecue2020role, daquin2024role}. Explanations of this kind are multi-hop and mechanism-oriented, closer to the way scientists reason about evidence than to a ranked list of features. Paths of this kind are the clearest instance of the knowledge-grounded explanations introduced in Section~\ref{sec:bg-xai}; physical constraints and governing equations ground explanations in the same sense, and together they underlie the two knowledge-informed families introduced in Section~\ref{sec:methods}.

\subsection{Domain Challenges in the Natural Sciences}
\label{sec:bg-challenges}
The properties that make scientific knowledge valuable also make explainability difficult. First, relational and hierarchical structure means that explanations confined to flat feature importances often fail to capture the mechanistic relationships scientists care about, and standard XAI techniques developed for tabular data, images, or text transfer imperfectly to graph- and constraint-structured domains. Second, scientific claims are fundamentally about causation, yet most learned models capture correlation; distinguishing mechanism from association requires causal assumptions and reasoning that attribution scores alone do not provide~\citep{pearl2009causality}. Third, scientific data are frequently sparse, noisy, and high-dimensional, leaving hypotheses underdetermined and explanations sensitive to confounding. Finally, the natural sciences typically lack ground-truth explanations against which a generated explanation can be checked: validation rests on consistency with existing literature, expert judgment, or costly prospective experiments, and the field still lacks shared, quantitative criteria for what constitutes a scientifically meaningful explanation~\citep{nauta2023anecdotal}. These challenges motivate the goal-based and knowledge-centric perspective developed in the remainder of this survey.

\section{Materials and Methods}
\label{sec:methods}
\subsection{Search Strategy and Screening}
Explainable AI for scientific discovery lies at the intersection of machine learning, knowledge representation, and the natural sciences, so the relevant work is dispersed across computer-science venues, domain journals, and preprint servers. To build a corpus that reflects this breadth while remaining transparent and reproducible, we followed the PRISMA 2020 guidelines~\citep{page2021prisma} and designed a multi-source search strategy that combines systematic searches of four complementary bibliographic databases with backward citation searching. We searched Google Scholar, for broad full-text indexing across venues and preprints; Scopus, for curated, peer-reviewed multidisciplinary coverage; PubMed, for depth in the life sciences; and Semantic Scholar, for computer-science and AI venues including conference proceedings. In each database we combined two families of terms, pairing explainability terms (for example, \emph{explainable}, \emph{interpretable}, \emph{attribution}) with scientific-discovery terms (for example, \emph{hypothesis generation}, \emph{drug} and \emph{materials discovery}, \emph{mechanism of action}), adapted to the syntax and coverage of the database, and restricted results to 2021--2025, a window of five complete years. Searches were conducted with the Publish or Perish software~\citep{poptool} and the native database interfaces between December 2025 and June 2026. Table~\ref{tab:queries_xai} summarizes the search in each database and the records it returned.

\begin{table}[htb!]
\centering
\scriptsize
\rowcolors{2}{gray!12}{white}
\caption{Multi-database search: the explainability $\times$ scientific-discovery query families applied in each database, with database-specific syntax, and the records returned (2021--2025).}
\label{tab:queries_xai}
\begin{tabular}{m{2.1cm}m{9.4cm}m{1.2cm}}
    \toprule
    Database & Search terms & Records \\
    \midrule

    Google Scholar &
    (``explainable AI'' OR XAI OR interpretable) AND (``scientific discovery'' OR ``scientific reasoning'') AND (science OR ``scientific research'') AND (``life sciences'' OR ``natural sciences'') AND (hypothesis OR mechanistic); and a second query narrowing the discovery term to ``hypothesis generation''.
    & 1{,}773 \\

    Scopus &
    (``explainable'' OR ``interpretable'' OR XAI) AND (``scientific discovery'' OR ``hypothesis generation'' OR ``drug discovery'' OR ``materials discovery'' OR ``symbolic regression'' OR ``equation discovery'' OR ``self-driving laborator*'' OR ``autonomous experimentation'')
    & 1{,}383 \\

    PubMed &
    (``explainable'' OR ``interpretable'' OR XAI)[tiab] AND (``drug discovery'' OR ``scientific discovery'' OR ``hypothesis generation'' OR ``gene regulatory'' OR ``molecular property'' OR ``symbolic regression'' OR ``materials discovery'')[tiab]
    & 672 \\

    Semantic Scholar &
    (``explainable'' \textbar{} ``interpretable'' \textbar{} XAI) + (``scientific discovery'' \textbar{} ``hypothesis generation'' \textbar{} ``symbolic regression'' \textbar{} ``equation discovery'' \textbar{} ``self-driving laboratory'' \textbar{} ``materials discovery'' \textbar{} ``drug repurposing'')
    & 804 \\
    \midrule
    \multicolumn{2}{l}{\textbf{Total records identified}} & \textbf{4{,}632} \\

    \bottomrule
\end{tabular}
\end{table}

A record was eligible for inclusion if it satisfied four conditions: (i) it applied an explainable-AI or interpretability technique, such as feature attribution, attention, intrinsically interpretable or symbolic models, or knowledge-graph and ontology-based reasoning; (ii) the technique served a task within the scientific discovery cycle (hypothesis generation, hypothesis validation, candidate prioritization, or experimental design) rather than prediction, diagnosis, or model benchmarking alone; (iii) the application targeted a natural-science domain in the life or physical sciences; and (iv) the work presented the interpretability or explainability of its method or output as part of its contribution. Works that used XAI purely for clinical decision support, operational forecasting, or methodological evaluation without a discovery goal were considered out of scope, as were database and web-server resource papers.

The search results were screened according to predefined exclusion criteria, including non-English publications, duplicate records, citations and patents, review articles, theses or dissertations, articles that were not open access and not accessible through university agreements, and studies considered out of scope. Preprints were eligible only if they had already accrued citations, taken as a minimal signal of community uptake; uncited preprints were excluded. Where a work was first made public between 2021 and 2025 as a preprint, as a paper presented at a conference, or by online publication ahead of its print issue, and its version of record is dated after 2025, we cite the version of record but count the work by the year in which it first became public, so the corpus window remains 2021--2025; this applies to eight works~\citep{taskin2026knowledge_51, hu2026enhancing_27, wu2026machine_53, di2025brieflow_62, ofer2025interfeat_68, chen2025applying_65, radford2025_66, ai2024active_21}.

Biomedical and clinical work was the most common borderline case. Such studies were included only when the explanation served a discovery goal, that is, when it proposed or tested a mechanism, target, biomarker, or candidate rather than supporting diagnosis or bedside decisions alone. For example, \citet{wen2023revealing_107} uses one-intervention causal explanation to surface linguistic markers of Alzheimer's disease as testable hypotheses, and \citet{qian2025exploring_91} exposes breast-cancer invasion mechanisms and candidate biomarkers; each yields a mechanism or biomarker rather than a diagnosis. Conversely, studies that applied XAI purely to clinical prediction, diagnosis, or risk scoring, without proposing or testing a mechanism, target, or candidate, were treated as out of scope. The residual \emph{Other biomedical / clinical} application area (Section~\ref{sec:landscape}) thus collects discovery-oriented biomedical works that lack a larger shared field, not clinical decision-support systems.

The screening was conducted in multiple stages: (1) automatic duplicate removal; (2) manual title screening to filter by language and scope; (3) abstract screening to assess eligibility; (4) an accessibility check to exclude unavailable papers. When eligibility remained uncertain after abstract screening, the full text of the article was examined.

\begin{figure}[htb!]
    \centering
    \includegraphics[width=\linewidth]{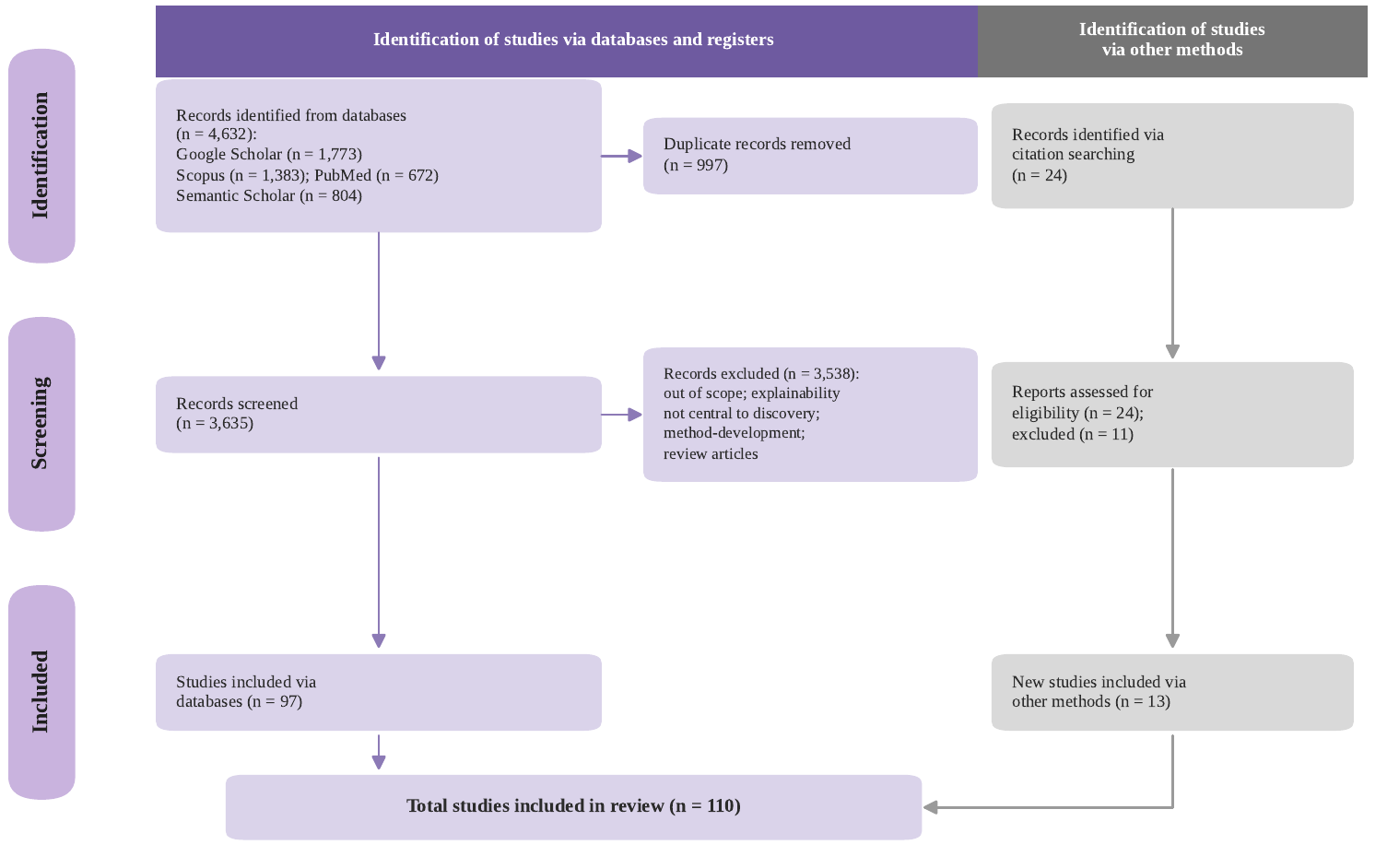}
    \Description{PRISMA flow diagram showing the records identified in four bibliographic databases and by backward citation searching, the records removed and screened, and the 110 included studies.}
    \caption{PRISMA 2020 flow diagram for the multi-database search, combining studies identified via the four bibliographic databases (Google Scholar, Scopus, PubMed, and Semantic Scholar) and via backward citation searching.}
    \label{fig:prisma_rw}
\end{figure}

Across the four databases, 4{,}632 records were identified (Google Scholar 1{,}773, Scopus 1{,}383, PubMed 672, and Semantic Scholar 804). After removing 997 duplicate records, 3{,}635 unique records were screened by title and abstract against the eligibility criteria. The large majority were excluded as out of scope, as explainable prediction or diagnosis without a discovery goal, as method-development work without a discovery application, as review articles, or as inaccessible, leaving 97 studies included via the databases. We complemented the database searches with backward citation searching over the reference lists of the included studies, assessing every candidate against the same criteria; this step contributed 13 further studies that the queries had not retrieved. The final corpus comprises 110 publications. The complete selection process, across both the database and citation-searching arms, is summarized in the PRISMA~\citep{haddaway2022prisma2020} flow diagram in Figure~\ref{fig:prisma_rw}.

Our aim is a transparent and reproducible map of this literature rather than an exhaustive enumeration of all related work; we therefore treat the resulting 110 works as a broad corpus and report our findings relative to it.

\subsection{Categorization}
The chosen works were categorized according to their goal in the scientific discovery cycle: Hypothesis Generation, Hypothesis Validation, Candidate Prioritization, and Experimental Design. Each study was assigned a primary goal corresponding to its main contribution and, when applicable, a secondary goal reflecting additional roles within the discovery process. The following sections discuss each goal in detail. The goals are presented in a sequence that reflects increasing operational specificity within the discovery cycle. Hypothesis Generation (Section~\ref{sec:hypgen}) addresses the most proactive role of XAI: introducing new candidate mechanisms into the scientific model space. Hypothesis Validation (Section~\ref{sec:hypval}) then examines whether model-derived hypotheses, predictions, or learned representations align with established theory. Candidate Prioritization (Section~\ref{sec:candpri}) reduces search spaces by ranking entities for further investigation. Finally, Experimental Design (Section~\ref{sec:expdes}) addresses the concrete operational question of which experiments to perform next. Although presented sequentially, these functions are not strictly linear; many works contribute across multiple goals, as discussed within each section.

Across the four goals, the surveyed works can be organized along three methodological families that recur throughout the literature and differ in the main way in which scientific knowledge informs the explanation. The first family, \textbf{KG and Ontology-driven} methods, leverages explicit knowledge representations such as curated interaction networks, biological ontologies, pathway databases, and literature-derived knowledge graphs to generate, validate, or prioritize scientific claims through structured reasoning and semantic inference. The second family, \textbf{Mechanistic and Structure-aware} methods, discovers or validates governing equations, regulatory networks, and functional relationships by imposing physical constraints, symbolic structure, logic programs, or biologically grounded representations that render learned models interpretable by design. The third family, \textbf{Data-driven and Attribution-based} methods, relies on feature attribution techniques (e.g., SHAP, attention, Grad-CAM), statistical pattern mining, and learned representations to externalize model-internal structure into scientifically interpretable objects, usually without explicit domain-level formalization. Three works in this family take a structured representation as input, such as pathway-enrichment features~\citep{tang2021explainable_69}, but still produce their explanations by attribution. The families are not mutually exclusive (individual works may combine elements from more than one), but they provide a consistent organizational axis across the discovery cycle. Each goal section that follows discusses the surveyed publications, organized into these three families in the order above. Secondary contributions of works whose primary goal lies elsewhere are discussed within the family paragraphs or at the end of each section.

The two axes characterize the role of an explanation in scientific discovery and the methodological approach used to produce it. In our synthesis, we also distinguish the form of the explanation produced, such as feature attributions, relational paths, symbolic rules, equations, or interpretable representations, from the evidence used to support its interpretation. This evidence may concern the faithfulness of an explanation to the model, its consistency with established scientific knowledge, or the experimental validation of the scientific claims it suggests.

Each work was coded against this two-axis scheme by reading its full text. The \emph{primary goal} was assigned from the discovery action that the explanation served, following the definitions above, and a single \emph{secondary goal} was recorded when a work made a clear additional contribution to another stage. The \emph{methodological family} was assigned from the main way in which scientific knowledge informs the explanations a method produces; when neither curated knowledge nor mechanistic constraints shape the explanation, the work was coded as Data-driven and Attribution-based. Finally, a \emph{structure} field recorded the specific structured representation embedded in the model, where present (for example, a knowledge graph, pathway, regulatory network, or physical constraint), and a dash for methods that embed no such representation, explaining through attribution over raw inputs or through structure discovered from the data, as in symbolic regression. Three further fields, defined in Appendix~A, record the form of the explanation (its artifact), where domain knowledge enters the method (the knowledge-integration point), and the validation the work reports. Coding was carried out by the authors using these definitions; borderline cases, typically works spanning two goals or two families, were resolved by re-reading the full text against the criteria and assigning the better-fitting label; a secondary goal records any remaining goal contribution, whereas a work that combines families keeps only the family that best describes how knowledge informs its explanation.

\begin{figure}[htb!]
    \centering
    \includegraphics[width=\linewidth, trim=0 44bp 0 0, clip]{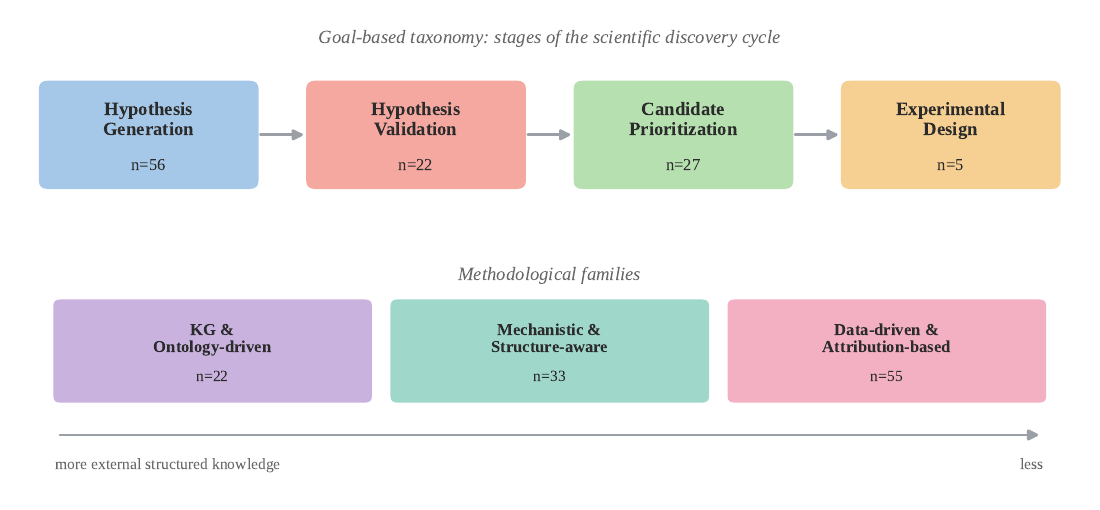}
    \Description{Diagram of the two-axis taxonomy: the four discovery goals in sequence (Hypothesis Generation, Hypothesis Validation, Candidate Prioritization, Experimental Design) above the three methodological families, each with its number of works.}
    \caption{The two-axis taxonomy used in this survey. Each work is mapped to a stage of the scientific discovery cycle (goal-based taxonomy, top) and to a methodological family defined by the main way in which scientific knowledge informs the explanation (bottom). Counts are primary-goal assignments.}
    \label{fig:taxonomy}
\end{figure}

\section{XAI Across the Scientific Discovery Cycle}
\label{sec:results}

\subsection{The Landscape of XAI for Scientific Discovery}
\label{sec:landscape}
Before examining each discovery goal in detail, we summarize how the 110 surveyed works are distributed across the two axes of the taxonomy defined in Section~\ref{sec:methods} and illustrated in Figure~\ref{fig:taxonomy}: their stage in the scientific discovery cycle and the methodological family they belong to. The rest of this section reads the corpus along these axes and frames the questions taken up in the per-goal sections that follow. Unless noted otherwise, counts refer to each paper's primary goal; a paper may also report a secondary goal, and we use \emph{appearances} for the combined primary and secondary occurrences. Throughout, we classify the \emph{form} and intended role of each explanation, not its measured quality or its demonstrated impact on discovery.

\begin{figure}[htb!]
    \centering
    \includegraphics[width=\linewidth]{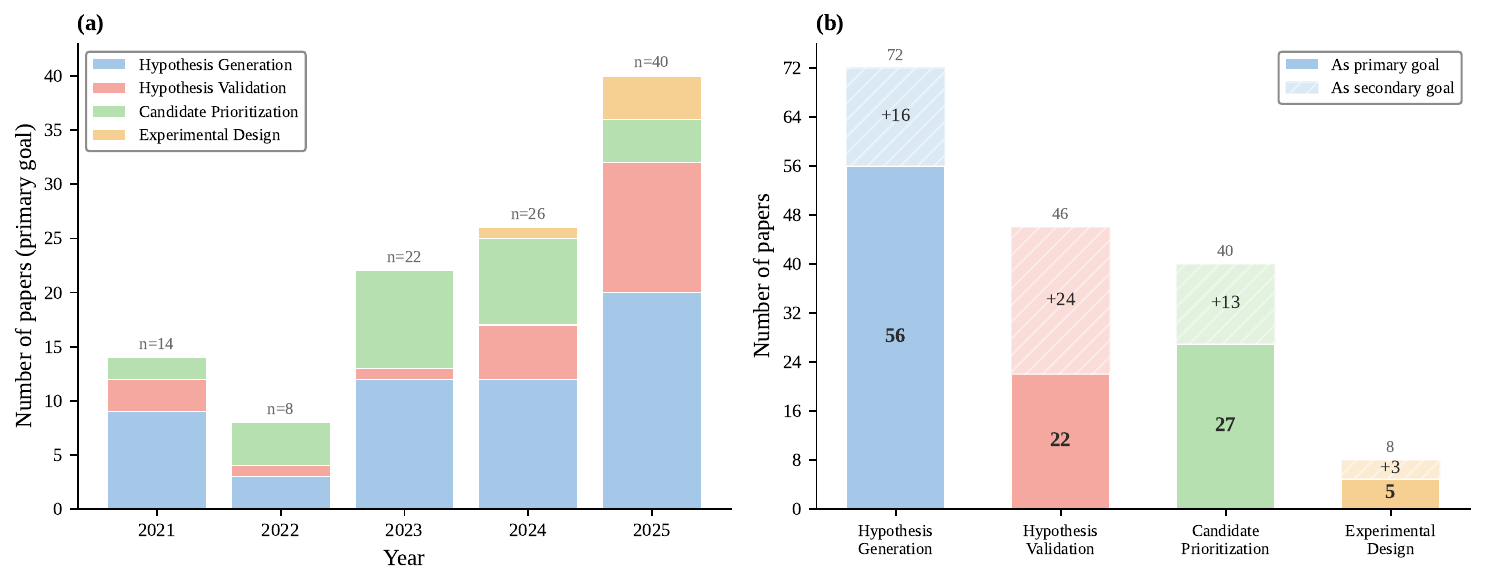}
    \Description{Two bar charts: the number of surveyed works per year, stacked by primary goal, and the number of works per discovery goal as primary and as secondary contribution.}
    \caption{Distribution of the 110 surveyed works over time, by primary goal (a), and across the four discovery goals as primary (solid) and secondary (hatched) contributions (b). Because a work may hold one primary and one secondary goal, panel (b) counts appearances rather than distinct works.}
    \label{fig:dist}
\end{figure}

Research on XAI for scientific discovery is recent and accelerating. The corpus spans 2021 to 2025, with 14, 8, 22, 26, and 40 publications per year (Figure~\ref{fig:dist}a); about 60\% (66 of 110) appeared in 2024 and 2025. Hypothesis Generation is present throughout and contributes the most works overall, Experimental Design appears only from 2024 onward, and Hypothesis Validation grows markedly, from one work in 2023 to five in 2024 and twelve in 2025. Although the counts are small, this suggests that attention is beginning to extend from proposing candidate mechanisms to checking them and planning experiments.

Coverage across the discovery cycle is uneven (Figure~\ref{fig:dist}b). As a primary goal, Hypothesis Generation dominates the corpus, appearing in 56 of the 110 works (51\%). It is followed at some distance by Candidate Prioritization, Hypothesis Validation, and Experimental Design, with 27, 22, and 5 works, respectively. These goals are not pursued in isolation: just over half of the works (56) also report a secondary goal. When secondary goals are included, the distribution rises to 72 appearances for Hypothesis Generation, 46 for Hypothesis Validation, 40 for Candidate Prioritization, and 8 for Experimental Design. Hypothesis Validation frequently plays a supporting role, appearing about as often as a secondary contribution (24) as a primary one (22), usually as a by-product of generation or prioritization. The most common pairing is a primary Hypothesis Generation work that also validates its output, observed in 15 works. Experimental Design remains the least studied stage under either count, suggesting that current XAI research clusters at the hypothesis-forming front of the discovery cycle and thins toward its experimental end. These stage-level counts are small, especially for Experimental Design, and are best read as trends rather than precise rates.

\begin{figure}[t!]
    \centering
    \includegraphics[width=\linewidth]{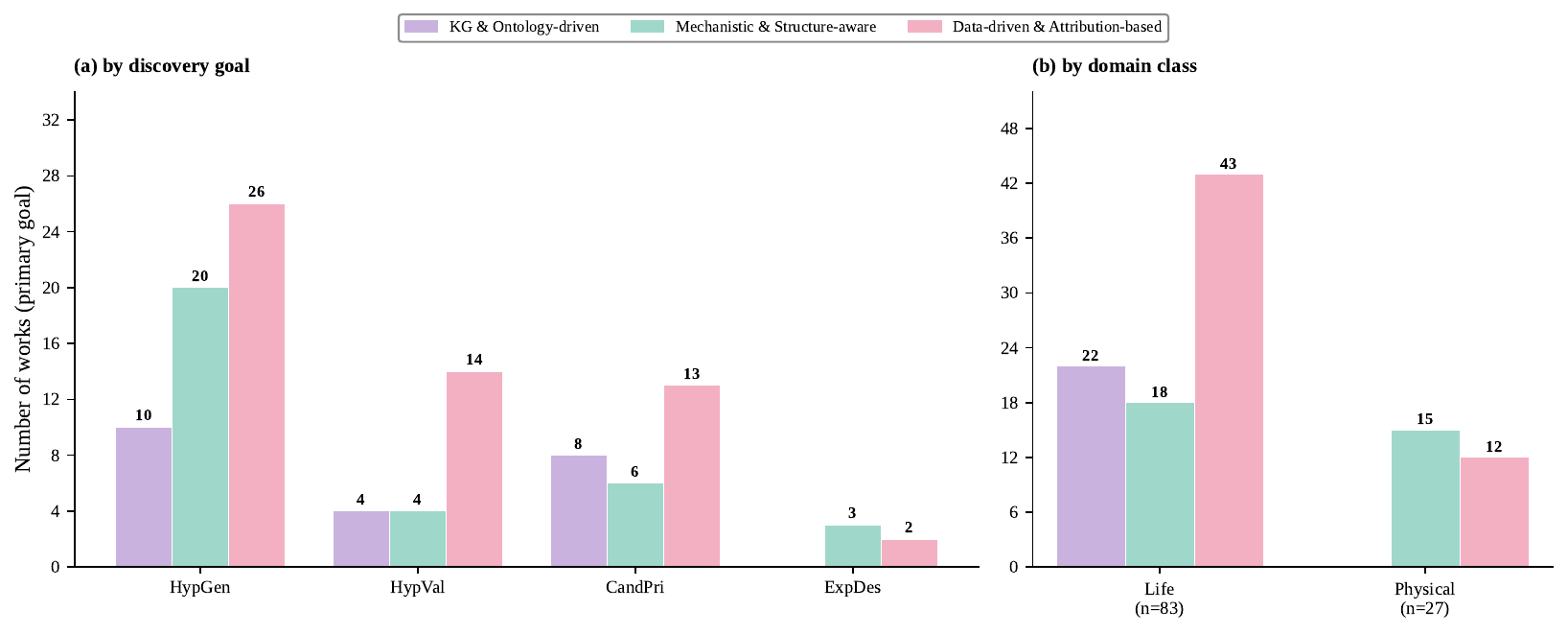}
    \Description{Two grouped bar charts of the number of works in each methodological family, by primary discovery goal and by domain class.}
    \caption{Methodological family by primary discovery goal (a) and by domain class (b). Data-driven methods lead every goal except the small Experimental Design set, where Mechanistic and Structure-aware methods account for three of the five works; KG and Ontology-driven methods concentrate in Hypothesis Generation and Candidate Prioritization, do not appear in Experimental Design, and occur only in the life sciences, while Mechanistic and Structure-aware methods lead in the physical sciences.}
    \label{fig:familygoal}
\end{figure}

Across the corpus, Data-driven and Attribution-based methods are the most common family (55 works, 50\%), ahead of Mechanistic and Structure-aware (33 works, 30\%) and KG and Ontology-driven methods (22 works, 20\%). Their balance shifts across both discovery goals and scientific domains (Figure~\ref{fig:familygoal}).

\begin{figure}[t!]
    \centering
    \includegraphics[width=0.92\linewidth]{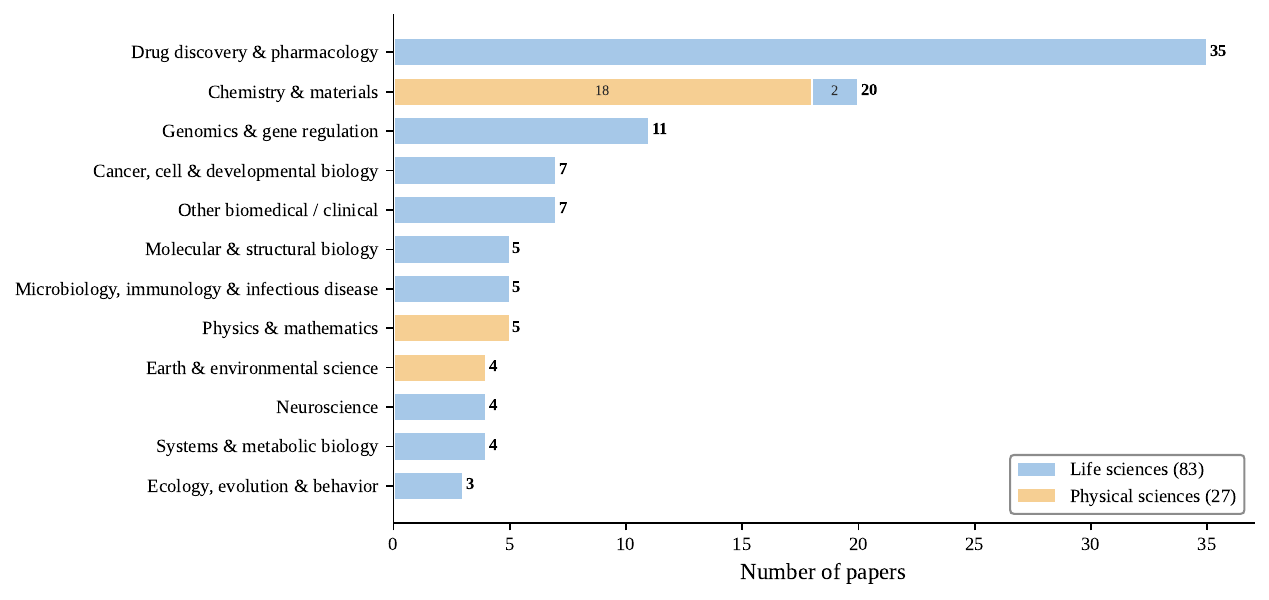}
    \Description{Bar chart of the number of surveyed works per application area, colored by life or physical sciences.}
    \caption{Surveyed works by application area, colored by domain class (life vs.\ physical sciences).}
    \label{fig:domain}
\end{figure}

Data-driven methods are the largest family in Hypothesis Generation, Validation, and Prioritization, most markedly in Validation (14 of 22); the five Experimental Design works, by contrast, are split between Mechanistic and Structure-aware (3) and Data-driven (2). KG and Ontology-driven methods concentrate in Hypothesis Generation (10) and Candidate Prioritization (8), where curated networks and ontologies support relational reasoning, and do not appear among the few Experimental Design works. Mechanistic and Structure-aware methods are most prominent in Generation (20), where equation and structure discovery yield intrinsically interpretable artifacts. The three families thus recur throughout the cycle, in proportions that shift from one stage to the next. The same families also split by domain: KG and Ontology-driven methods appear only in the life sciences (all 22 such works), whereas Mechanistic and Structure-aware methods lead in the physical sciences, with 15 of 27 works (Figure~\ref{fig:familygoal}b).

Whether a method embeds an explicit structured representation largely follows the family split: all 22 KG and Ontology-driven works and 28 of the 33 Mechanistic and Structure-aware works embed one, against 3 of the 55 Data-driven works. Fifty-seven of the 110 works (52\%) embed no explicit external structured representation, while the remaining 53 draw on knowledge graphs, ontologies, biological or regulatory networks, curated chemical or molecular structure, or physical and logical constraints. Most of the unstructured half (41 of 57) explain through feature attribution over raw inputs; the others yield rules, networks or modules, an experimental policy, or, in five symbolic and equation-discovery works, an interpretable functional form. Most structured works fall in Generation and Prioritization (40 of 53), in line with the size of those goals, and they tend to express explanations as relational paths or constraint-satisfying structures rather than feature rankings; we return to how this shapes the form and role of explanations (RQ3) in Section~\ref{sec:discussion}.

The corpus is dominated by the life sciences (83 of 110) over the physical sciences (27), and spans a broad range of application areas led by drug discovery and pharmacology, chemistry and materials, and genomics (Figure~\ref{fig:domain}). The application areas aggregate each paper's specific domain into broader fields; clinical and biomedical work is counted within the life sciences, the residual \emph{Other biomedical / clinical} category collects life-science works without a larger shared field, and \emph{Physics \& mathematics} groups a natural science with a closely related formal one.

\begin{table*}[b!]
\centering
\caption{Synthesis of the 110 works by discovery goal and methodological family (primary-goal counts): predominant explanation artifact, life/physical-science split, and the validation reported. Works that report expert assessment, prospective experimental validation, or closed-loop deployment are counted and cited in the last column.}
\label{tab:synthesis}
\footnotesize
\setlength{\tabcolsep}{5pt}
\renewcommand{\arraystretch}{1.2}
\begin{tabular}{@{}p{3.8cm}cp{3.0cm}cp{5.0cm}@{}}
\toprule
\textbf{Methodological family} & \textbf{n} & \textbf{Predominant artifact} & \textbf{Life\,/\,Phys.} & \textbf{Validation reported} \\
\midrule
\multicolumn{5}{@{}l}{\textit{Hypothesis Generation} (n = 56)} \\
\quad KG \& Ontology-driven & 10 & Knowledge-graph paths & 10\,/\,0 & Retrospective; 1 expert~\citep{ofer2025interfeat_68} \\
\quad Mechanistic \& Structure-aware & 20 & Equations, symbolic forms & 8\,/\,12 & Retrospective; 4 prospective~\citep{ingolfsson2022machine_10, liao2023deciphering_16, chen2025applying_65, qian2025exploring_91}; 1 illustrative~\citep{kang2025temporal_60} \\
\quad Data-driven \& Attribution-based & 26 & Feature attribution & 20\,/\,6 & Retrospective; 1 expert~\citep{wellawatte2025human_49}; 1 prospective~\citep{wong2024discovery_93} \\
\midrule
\multicolumn{5}{@{}l}{\textit{Hypothesis Validation} (n = 22)} \\
\quad KG \& Ontology-driven & 4 & Knowledge-graph paths & 4\,/\,0 & Retrospective; 1 expert~\citep{nunesRewarding2025_57} \\
\quad Mechanistic \& Structure-aware & 4 & Equations, symbolic forms & 3\,/\,1 & Retrospective \\
\quad Data-driven \& Attribution-based & 14 & Feature attribution & 11\,/\,3 & Retrospective \\
\midrule
\multicolumn{5}{@{}l}{\textit{Candidate Prioritization} (n = 27)} \\
\quad KG \& Ontology-driven & 8 & Knowledge-graph paths & 8\,/\,0 & Retrospective; 2 expert~\citep{stork2023explainable_78, huang2024foundation_80}; 1 closed-loop~\citep{youn2022knowledge_9} \\
\quad Mechanistic \& Structure-aware & 6 & Networks, feature attribution & 5\,/\,1 & Retrospective; 2 prospective~\citep{wu2024towards_31, estebanmedina2024the_109} \\
\quad Data-driven \& Attribution-based & 13 & Feature attribution & 10\,/\,3 & Retrospective; 2 prospective~\citep{fujii2023discovery_97, tao2023discovery_103} \\
\midrule
\multicolumn{5}{@{}l}{\textit{Experimental Design} (n = 5)} \\
\quad Mechanistic \& Structure-aware & 3 & Experimental policy & 2\,/\,1 & Retrospective; 1 closed-loop~\citep{desai2025autoscilab_82} \\
\quad Data-driven \& Attribution-based & 2 & Experimental policy, feature attribution & 2\,/\,0 & Retrospective; 1 closed-loop~\citep{radford2025_66} \\
\bottomrule
\end{tabular}
\end{table*}

Table~\ref{tab:synthesis} consolidates the corpus along both axes at once, and three patterns stand out. The explanation artifact tracks the methodological family: KG and Ontology-driven methods explain through knowledge-graph paths, Mechanistic and Structure-aware methods through equations, symbolic forms, and networks, and Data-driven methods through feature attribution. The domain skew is concentrated in the Mechanistic family, which supplies most of the physical-science work, whereas KG and Ontology-driven methods are entirely life-science and Data-driven methods predominantly so. Most consequentially, validation rarely rises above retrospective consistency: only nine works report prospective experimental validation, five in Hypothesis Generation and four in Candidate Prioritization, and three operate in a closed loop, two of them in Experimental Design. Seven of these twelve works are Mechanistic and Structure-aware; none has Hypothesis Validation as its primary goal, as expected for a goal defined by consistency with established knowledge. The complete per-study coding underlying this synthesis is provided as Table~\ref{tab:s_corpus} in the appendix.

\subsection{Hypothesis Generation}
\label{sec:hypgen}
The publications categorized under Hypothesis Generation (Table~\ref{tab:hypothesis_generation}) focus on methods that move beyond explaining existing predictions to actively introducing new mechanistic relationships, structural rules, or governing principles into the scientific model space. In contrast to Hypothesis Validation, which evaluates whether model-derived hypotheses, predictions, or learned representations align with established theory, Hypothesis Generation proposes previously unencoded structure that can be debated, tested, and refined. Here, interpretability is constructive, not just diagnostic: what matters is not the prediction itself but what the explanation proposes, whether a candidate equation, regulatory interaction, functional module, causal pathway, or set of attributed features read as a mechanistic hypothesis, a potential scientific claim in its own right.


Among \textit{KG and Ontology-driven approaches}, several works ground hypothesis generation in curated ontologies, biological interaction networks, and structured knowledge representations~\citep{sousa2023explainable_17, wang2023knowledge_11, bradshaw2024hypothesis_24, geraci2024machine_26, xu2022interpretable_87}. These approaches leverage formal biomedical ontologies, Gene Ontology fingerprint networks, and interaction network topology to propose novel protein-protein interactions, gene functions, gene-phenotype links, and disease-specific mechanistic subtypes across diverse biomedical domains. Network-guided perturbation analysis extends this strand by interpreting multivariate metabolomic models through communities of a curated metabolic network~\citep{kuligowski2025interpretation_50}. A complementary strand addresses literature-based and knowledge-graph-driven discovery, where interpretable tensor factorization over MeSH and UMLS concepts~\citep{wang2021interhg_75}, KG-augmented language model reasoning~\citep{ofer2025interfeat_68}, retrieval-augmented language models operating over curated biomedical knowledge graphs~\citep{pelletier2024explainable_76}, and graph-autoencoder link prediction with reinforcement-learning path traversal and language-model assessment of the paths~\citep{zhang2025bioscientist_67} generate hypotheses by linking concepts and mining emerging associations from the biomedical literature. Across these approaches, interpretability comes from explicit reasoning paths and evidence linked to known concepts, so that a hypothesis can be traced back to the facts that support it.

Within the \textit{Mechanistic and Structure-aware} family, equation and symbolic discovery methods exemplify intrinsic interpretability, where the discovered functional form is itself the scientific artifact. Several works address this through symbolic regression, theory-guided genetic programming, transformer-based equation inference, large language model (LLM)-guided concept libraries, and shape arithmetic expressions~\citep{cornelio2023combining_14, becker2023predicting_18, rodriguez2024physics_28, grayeli2024symbolic_30, kacprzyk2024shape_35, kang2025temporal_60, iyer2025interpretable_98, herath2021genetic_2}, spanning domains from classical mechanics and quantum chemistry to materials science and Earth system science. Among these, \citet{cornelio2023combining_14} combined symbolic regression with automated theorem proving to distinguish empirically similar expressions through logical consistency, while \citet{rodriguez2024physics_28} discovered a new orbital-free DFT kinetic energy functional from the theoretical energies of only five atoms. Constraint-guided and network-based discovery methods constitute a complementary strand, embedding domain knowledge into the learning process~\citep{ingolfsson2022machine_10, alam2023functional_20, wander2024using_33, ayensa2025predicting_55, flaschel2021unsupervised_77, chen2025applying_65, martini2025switchtfi_59, oubounyt2023de_111, qian2025exploring_91, jung2023machine_96}. These range from multiscale membrane simulations with lipid fingerprint analysis~\citep{ingolfsson2022machine_10} and phylogenetic motif representations for regulatory hypothesis discovery~\citep{alam2023functional_20} to constitutive law discovery, addressed both by physically guided neural networks~\citep{ayensa2025predicting_55} and by equilibrium-constrained sparse regression that recovers interpretable hyperelastic laws from displacement and force data alone~\citep{flaschel2021unsupervised_77}, and logic-based regulatory network models with language-model-assisted gap filling~\citep{chen2025applying_65}. Others apply knowledge-guided machine learning to patterns of surface-area change in lakes and reservoirs~\citep{wander2024using_33}, identify the gene regulatory networks and transcription factors that drive cell differentiation~\citep{martini2025switchtfi_59}, reconstruct transcriptional regulatory network modules that differentiate single-cell clusters~\citep{oubounyt2023de_111}, and study breast cancer invasion and migration with a sparse gene--pathway--compound network~\citep{qian2025exploring_91}. Within this second strand, knowledge-structured architectures follow the same logic: \citet{liao2023deciphering_16} built an interpretable-by-design network for RNA splicing and experimentally validated previously uncharacterized components of the splicing logic that it revealed, and \citet{gavriilidis2025apnet_39} explained a pathway-masked sparse neural network with SHAP to identify candidate drivers of COVID-19 severity. Both strands share a commitment to ensuring that generated hypotheses align with established physical or biological principles.

\textit{Data-driven and Attribution-based approaches} discover patterns, structural rules, and functional modules through feature attribution, statistical pattern mining, and learned representations, usually without explicit domain-level formalization. Several works employ gradient-based attribution, SHAP, attention mechanisms, tree-ensemble feature importances, or input ablation to uncover structure--property relationships and candidate biomarkers~\citep{friederich2021scientific_3, choi2022beyond_6, janizek2023uncovering_19, delavari2023artificial_13, sharma2024whalelm_36, sun2025explainable_101, seal2024pixels_23}, extracting interpretable rules, visual attributions, or structural alerts across domains ranging from molecular chemistry and pharmacogenomics to behavioral ecology and animal communication. Two works whose primary goal is Hypothesis Validation also generate hypotheses in this way~\citep{zhang2025predicting_56, contino2025unveiling_108}. A further group applies layer-wise relevance propagation and similar attribution methods to omics and population data, nominating novel trait-associated loci in genome-wide association studies~\citep{mieth2021deepcombi_72}, microbe--phenotype associations in the skin microbiome~\citep{carrieri2021explainable_74}, and per-cell gene regulatory networks from single-cell expression~\citep{keyl2023single_73}. Interpretable neural architectures also nominate gene expression biomarkers for disease phenotypes~\citep{jin2021ecmarker_92} and cell-type-specific genes from single-cell data~\citep{he2025sckan_112}. Feature importance identifies the synchrotron descriptors that govern fuel-cell electrocatalyst performance~\citep{baliyan2025machine_104}, and a causally aware counterfactual explanation method ranks the part-of-speech features that distinguish patients with Alzheimer's disease from controls~\citep{wen2023revealing_107}. \citet{srinivasan2024identification_25} combined CNN-based detection of functional groups in spectra with literature-derived reaction templates to generate candidate reaction networks for complex feedstocks, and \citet{hu2025automating_40} paired a multi-agent system that mines an LLM-built literature knowledge graph with SHAP analysis of yield predictors to recommend electrocatalysts and the descriptors behind them. \citet{wong2024discovery_93} trained ensembles of graph neural networks on the antibiotic activity and human cell cytotoxicity of 39,312 compounds and used Monte Carlo tree search over the molecular graph to extract the chemical substructures, or rationales, behind each prediction, so that the output is a candidate structural class rather than a single compound; one such class was then confirmed experimentally. Interpretable rule-distillation, network-inference, clustering, and aging-clock models further extend this family by identifying structure in high-dimensional biological data~\citep{croydon2024repeated_29, lichtarge2025metabolink_54, di2025brieflow_62, libert2025mathematical_61, greene2021new_70}, ranging from decision stumping for gene rule discovery to interpretable cell-population discovery in cytometry data, phenotypic clustering for pooled screening, cell-specific metabolic pathways in longitudinal data, and a model of biological age built from physiological traits. Other approaches extend pattern discovery to further data types and explanation formats: \citet{floricel2021thalis_4} employed association rule mining with interactive visual analytics in oncology, \citet{choi2024explainable_22} applied LDA topic modeling and TreeSHAP-explained gradient boosting for dietary risk factor identification, \citet{hardstone2025extension_48} applied multidimensional voxel-based lesion mapping for brain--behavior hypothesis generation, and \citet{wellawatte2025human_49} combined explainable ML with retrieval-augmented language models for structure--property hypothesis generation. What makes these methods interpretable is mainly post hoc attribution, in some cases combined with sparse or transparent models, which lets discovered patterns be read as plausible mechanistic hypotheses.

Several publications whose primary goal is Candidate Prioritization also contribute secondary outputs to Hypothesis Generation; for example, \citet{dai2021attention_5} applied transformer attention to reveal context-dependent glycan structural determinants as functional hypotheses. \citet{youn2022knowledge_9} employed knowledge graph link prediction, with inferred missing links constituting previously unknown antibiotic resistance genes. \citet{seal2024insights_34} mined structural alerts for drug-induced cardiotoxicity from the labeled dataset and interpreted them mechanistically. \citet{stork2023explainable_78} produced reinforcement-learning knowledge-graph paths that double as mechanistic hypotheses for repurposing, and \citet{ma2023kgml_81} attached mechanism-of-action paths to its drug--disease treatment predictions. In these cases, the interpretability machinery developed for candidate selection naturally generates hypothesis-level outputs that enrich the scientific model space independently of the prioritization context.

Across all three families, interpretable models turn statistical structure into explicit scientific objects. Whether an equation, a regulatory rule, an interaction network, or a causal pathway, the resulting hypothesis is something a scientist can inspect, challenge, and test experimentally. Interpretability here does more than explain a computation; it puts the model's output in a form scientists can examine and build on.

Despite their diversity, common epistemic limitations arise. First, constrained search spaces (manually curated equation libraries, predefined motif sets, existing knowledge graphs, or domain-specific feature spaces) shape the hypothesis space and may bias discoveries toward extensions of prior knowledge rather than genuine novelty. Second, interpretability does not guarantee mechanistic correctness: symbolic expressions, inferred links, or attributed features may fit observed data while remaining underdetermined with respect to true causal structure, particularly in sparse or confounded regimes. Third, only five works with Hypothesis Generation as their primary goal report prospective experimental validation of their hypotheses~\citep{ingolfsson2022machine_10, liao2023deciphering_16, chen2025applying_65, qian2025exploring_91, wong2024discovery_93}, leaving the practical discovery yield of these methods largely unquantified. Finally, if training data or knowledge graphs reflect historical biases in what has been studied, generated hypotheses may systematically exclude underexplored areas of the scientific landscape.

\subsection{Hypothesis Validation}
\label{sec:hypval}
Having examined approaches that generate novel mechanistic proposals, we now turn to methods that check such proposals against what is already known. The publications categorized under Hypothesis Validation (Table~\ref{tab:hypothesis_validation}) assess whether model-derived hypotheses, predictions, or learned representations are consistent with established theory, experimental evidence, or mechanistic principles, that is, whether a model has captured meaningful biological or physical structure. We use \emph{validation} here for this consistency or plausibility assessment against established knowledge, which often involves comparing learned representations or model-derived explanations with existing knowledge, rather than empirically testing new scientific hypotheses.

Within the \textit{KG and Ontology-driven family}, several works leverage structured biological networks and curated pathway ontologies to validate predictions at the network or pathway level. In drug discovery, \citet{schatz2021explaining_86} fact-checked drug-discovery hypotheses against knowledge-graph patterns, and \citet{nunes2024drug_102} validated drug repurposing hypotheses with knowledge-graph-based explanations. \citet{zhang2024prompt_105} turned the explanatory subgraphs of a knowledge-graph reasoning model into prompts for fine-tuned biomedical language models, which generate natural language explanations of synthetic lethality gene pairs. \citet{nunesRewarding2025_57} used reinforcement learning to find explanatory paths for drug repurposing hypotheses in a biomedical knowledge graph, rewarding fidelity and relevance and correcting for node-degree bias. As secondary contributions, \citet{yang2022deep_84} validated drug mechanisms of action through path reasoning over a multilayer biological network, and \citet{hu2026enhancing_27} checked predicted drug indications against clinical-trial and literature evidence, with their explanation paths inspected together with medical experts. These approaches ground validation in curated, manually validated network structures, where scientific plausibility is directly tied to consistency with established biological networks and pathway ontologies.

\textit{Mechanistic and Structure-aware approaches} enforce or extract mechanistic constraints to validate that learned representations correspond to known physical or biological principles. \citet{perez2024modeling_37} integrated neural networks with biomechanical ODE-based constraints to produce interpretable mechanotransduction parameters, with fits evaluated on cat, rat, and human afferent recordings, while \citet{taskin2026knowledge_51} integrated LLMs into symbolic regression to evaluate whether guided equation search improves recovery of known physical laws under noise and increasing equation complexity. \citet{liu2021transynergy_89} built a mechanism-driven network for drug-combination synergy prediction that models drug action through gene dependency, gene--gene interaction, and drug--target interaction, and used a Shapley-based gene set enrichment analysis to identify the genes that contribute to predicted synergy. \citet{proietti2024explainable_83} inserted concept-whitening layers into a graph neural network so that its latent axes align with molecular descriptors, which are then traced back to the atoms that drive them. Several works from other goals also validate mechanistic structure as secondary contributions. Equation discovery and symbolic methods~\citep{cornelio2023combining_14, kacprzyk2024shape_35, rodriguez2024physics_28} validate that rediscovered expressions satisfy formal logical constraints, known physical constants, or DFT benchmarks. Domain-specific validation is performed across hydrology~\citep{herath2021genetic_2}, structural biology~\citep{ingolfsson2022machine_10}, gene regulation~\citep{alam2023functional_20}, immunology~\citep{gavriilidis2025apnet_39}, and systems biology~\citep{ai2024active_21, ai2025boolean_42}, where discovered model structures, lipid fingerprints, predicted regulatory relationships, pathway-level predictions, and gene function hypotheses are validated against established domain knowledge through theory comparison, experimental evidence, or systematic hypothesis elimination.

\textit{Data-driven and Attribution-based approaches} form the largest family, employing feature attribution, attention mechanisms, or latent factor analysis to validate that important model components correspond to known biological, chemical, or physical patterns. \citet{etheredge2021decontextualized_1} showed that the latent variables of a variational ladder autoencoder pretrained with decontextualized samples (DHRL), trained on guppy and butterfly images, are disentangled with respect to known variety and species labels and map to interpretable color-pattern traits. In toxicology and drug discovery, attribution-based validation has confirmed alignment between learned features and established mechanisms through attention-augmented subgraph attribution for toxicophore validation~\citep{lee2025prediction_58}, residue-level attribution for protein--protein interface predictions~\citep{shao2025med_64}, and chemically meaningful substructure-masking explanations aligned with structure--activity knowledge for molecular property prediction~\citep{wu2023chemistry_79}. In multi-omics and chromatin biology, \citet{luo2025deca_44} validated Vision Transformer attention patterns against experimental chromatin interaction evidence, and \citet{yasrab2025decoding_63} interpreted MOFA-based multi-omics factors through pathway enrichment and language model summarization, validating alignment with established cancer hallmarks. Attribution-based validation also extends across diverse domains: automated SHAP-based biological validation across omics datasets~\citep{strudwick2025autoxai4omics_41}, mechanistic feature validation in catalysis~\citep{wu2026machine_53}, and LLM-derived molecular property rule validation through statistical testing~\citep{zheng2025large_52}. Two further works address drug mechanisms: an interpretable bioactivity model recovers known links between chemical moieties and antibiotic mechanisms of action~\citep{mongia2022an_94}, and attribution over a graph neural network for drug response prediction highlights salient functional groups of drugs and their interactions with cancer genes~\citep{wang2025drug_116}. Attribution is likewise checked against the known target annotations of drugs~\citep{contino2025unveiling_108}, against the physics of gas adsorption in metal--organic frameworks~\citep{teng2024interpretable_100}, and against known structural alerts for baseline toxicity and for specific toxic modes of action toward nitrifiers~\citep{zhang2025predicting_56}. Secondary validations confirm alignment between discovered patterns and established knowledge in computational chemistry~\citep{friederich2021scientific_3}, animal communication~\citep{sharma2024whalelm_36}, image-based phenotypic profiling, where SHAP values of Cell Painting features are mapped to cell-health phenotypes~\citep{seal2024pixels_23}, aging biology~\citep{libert2025mathematical_61}, cancer pharmacogenomics, where pathway-enrichment explanations are checked against known drug-response biology~\citep{tang2021explainable_69}, cancer immunology, where candidate response biomarkers are confirmed across independent cytometry cohorts~\citep{greene2021new_70}, the skin microbiome~\citep{carrieri2021explainable_74}, and electrocatalysis, where SHAP descriptors are checked against the authors' electronic-structure analysis~\citep{sun2024interpretable_71}. Across these studies, validation operates through post hoc consistency checking, where learned representations or explanations are evaluated against known patterns rather than through explicit mechanistic constraints during learning.

A notable characteristic of the Hypothesis Validation category is that twenty-four of the forty-six studies are secondary contributions, with hypothesis validation embedded within work primarily aimed at other discovery goals such as Hypothesis Generation or Candidate Prioritization. This pattern reflects the inherent dual nature of interpretability and validation in machine learning for science: systems designed to generate or prioritize hypotheses simultaneously produce interpretable outputs that can be validated against known mechanisms, so validation is often integrated with those goals rather than treated as a separate downstream stage.

The category also has clear limitations. Because validation here means consistency with existing knowledge, a positive result shows that a model has recovered what is known but cannot show that it will recover what is not, and none of the 22 primary works follows its validation with a prospective test. Attribution- and attention-based validation identifies associations but need not establish causal necessity, a distinction that matters when validation evidence is used to justify downstream experimental decisions. Results based on synthetic, simulated, or in vitro data may not capture real-world biological heterogeneity. Systematic frameworks for translating validation outcomes into iterative hypothesis refinement also remain underdeveloped, leaving open how validation evidence should inform downstream practice.

\subsection{Candidate Prioritization}
\label{sec:candpri}
While Hypothesis Validation focuses on consistency with known mechanisms, Candidate Prioritization addresses the challenge of reducing large search spaces to identify the most promising entities for experimental investigation. The publications categorized under Candidate Prioritization (Table~\ref{tab:candidate_prioritization}) address how to rank, score, or stratify entities, such as genes, proteins, compounds, pathways, or patients, according to their relevance for further study. In scientific discovery, this stage seeks to guide resource allocation by determining which hypotheses or entities merit priority, enabling researchers to focus experimental efforts on the most informative candidates rather than exhaustively testing all possibilities.


In the \textit{KG and Ontology-driven family}, \citet{youn2022knowledge_9} developed an antibiotic resistance knowledge graph with link prediction that stacks the Path Ranking Algorithm with a multilayer perceptron, producing probability-scored hypotheses that were validated in wet-lab experiments. \citet{hu2026enhancing_27} proposed BioPathNet, a path-based GNN that ranks drug candidates through interpretable biological path evidence. Drug repurposing is a particularly active strand: \citet{huang2024foundation_80} introduced a graph foundation model (TxGNN) that ranks indications and contraindications for thousands of diseases under zero-shot conditions while exposing multi-hop knowledge-graph rationales, \citet{ma2023kgml_81} coupled drug--disease treatment ranking with mechanism-of-action path descriptions, and \citet{stork2023explainable_78} used reinforcement-learning traversal of a biomedical knowledge graph to produce ranked predictions accompanied by explanatory paths. Related work ranks target--disease pairs for indication expansion with shortest-path predictions over a knowledge graph~\citep{gurbuz2022knowledge_85}, and \citet{yang2022deep_84} ranked repurposable drugs through path reasoning over a multilayer biological network. In each case the explanation takes the form of a path through the graph. \citet{kim2025expdrug_88} followed a different route: an interpretable neural network scores biological pathways by layer-wise relevance propagation, and these scores drive a random walk over a biomedical knowledge graph that prioritizes drug candidates.

Among \textit{Mechanistic and Structure-aware methods}, \citet{wu2024towards_31} integrated flux balance analysis with machine learning for metabolic target ranking, with experimental validation confirming improvements in ethanol yield. Other works in this family prioritize regulators of cell state transitions with a mechanism-informed network~\citep{xi2025a_90}, drug targets and repurposable drugs for COVID-19 through controllability analysis of the human protein interaction network~\citep{wei2023total_106}, synergistic drug combinations and their biomarkers by simulating cancer cells on a curated signaling network~\citep{papp2024network_114}, and candidate molecules with a graph neural network whose output is fused with theoretical mechanism calculations~\citep{chen2023md_99}. A further work in this family reports prospective validation: \citet{estebanmedina2024the_109} combined a mechanistic model of the signaling circuits of retinitis pigmentosa with an explainable random forest to prioritize drug targets, five of which were validated in a mouse model of the disease. These approaches combine domain-specific models with statistical scoring while maintaining grounding in established physical or biochemical constraints.

\textit{Data-driven and Attribution-based approaches} prioritize candidates by learning scoring functions from data and explaining ranking decisions through feature or representation importance. Graph-based and transformer methods score molecular entities through attention mechanisms or chemistry-informed representations~\citep{dai2021attention_5, mohapatra2022chemistry_7, xie20252_46}, while \citet{seal2024insights_34} trained cardiotoxicity classifiers over chemical and biological feature spaces and mined structural alerts from the labeled data. \citet{tang2021explainable_69} ranked anticancer drug response with a pathway-based deep network whose pathway-enrichment features render the predictions explainable, and \citet{sun2024interpretable_71} paired density-functional-theory high-throughput screening with SHAP attribution to prioritize nitrogen-reduction electrocatalysts. Interpretable regression and Bayesian approaches address prioritization in neurology~\citep{waury2023deciphering_15} and, as a secondary contribution, pharmaceutical formulation~\citep{radford2025_66}. Further works prioritize drug targets from the biomedical literature, either by attributing each prediction to retrieved evidence~\citep{patel2025retrieve_95} or with word embeddings trained on historical corpora~\citep{narganescarln2023a_110}. Another ranks therapeutic targets through feature importance analysis of a multimodal aging clock~\citep{urban2023precious1gpt_115}. \citet{yang2024a_113} prioritized repurposable drugs for pain with a compound--protein interaction model built on molecular image and protein structure representations, and explained its predictions with Grad-CAM heatmaps over the ligand images. \citet{fujii2023discovery_97} trained interpretable models on defect-chemistry descriptors to identify synthesizable proton-conducting inorganic solids, two of which were discovered in the first two synthesis trials. \citet{tao2023discovery_103} screened a library of more than eight million hypothetical polyimides with explainable machine learning that relates chemical substructures to thermal and mechanical properties, and synthesized one of the three top candidates. Here interpretability rests on statistical associations, such as attention weights, feature importance, or learned representations, rather than on validated causal explanations.

Several works whose primary goal lies elsewhere also contribute to Candidate Prioritization as secondary outputs. KG and Ontology-driven secondary contributions include GO fingerprint-based gene ranking~\citep{wang2023knowledge_11}, ontology-based generation of candidate gene--phenotype pairs in rare disease~\citep{bradshaw2024hypothesis_24}, network-based therapeutic target ranking in neurodegeneration~\citep{geraci2024machine_26}, graph-autoencoder-based drug candidate ranking for repurposing~\citep{zhang2025bioscientist_67}, and retrieval-augmented therapeutic recommendation for cardiomyopathy~\citep{pelletier2024explainable_76}. In the Data-driven family, \citet{strudwick2025autoxai4omics_41} contributes to prioritization by scoring and ranking biomarker candidates through automated SHAP-based analysis across diverse biological domains, and \citet{mieth2021deepcombi_72} prioritizes SNPs by layer-wise relevance to nominate loci for multiple-hypothesis testing; \citet{hu2025automating_40} recommends catalyst candidates retrieved by its multi-agent system.

Two limitations recur across the candidate prioritization literature. Validation strategies vary substantially: while four studies include prospective experimental validation~\citep{wu2024towards_31, fujii2023discovery_97, estebanmedina2024the_109, tao2023discovery_103} and one iterates between prediction and wet-lab testing~\citep{youn2022knowledge_9}, many rely on retrospective evaluation against known labels, which limits assessment of genuine discovery potential in truly novel screening scenarios. Practical deployment is also insufficiently addressed, including integration with laboratory workflows, cost-benefit analysis of experimental screening, and the data-curation burden of knowledge-graph construction, all of which may limit real-world adoption by experimental scientists.

\subsection{Experimental Design}
\label{sec:expdes}
The final goal addresses the most operational stage of the discovery cycle: determining not what to investigate conceptually, but which specific experiments to perform. The publications categorized under Experimental Design (Table~\ref{tab:experimental_design}) focus on how to strategically select experiments to accelerate scientific discovery while minimizing cost and resource expenditure. Rather than explaining a fixed predictive model after the fact, these works use machine learning to decide which experiment to perform next, and interpretability either shapes that decision or explains the model that drives it.


Experimental Design stands apart from the other discovery goals: within our corpus, none of the five primary Experimental Design papers,\footnote{Two of these five, \citet{ai2024active_21} and a companion journal article by the same authors, \citet{ai2025boolean_42}, are counted as separate publications but represent a single line of work; the five primary Experimental Design papers thus span four research groups.} or the eight appearances once secondary goals are included, uses a knowledge graph or ontology-driven approach. With so few works, we read this as an observation about the corpus rather than a general pattern: experiment selection here relies on either mechanistic reasoning from structured symbolic models or data-driven statistical optimization.

The \textit{Mechanistic and Structure-aware approaches} leverage explicit symbolic models to guide experiment selection through interpretable reasoning. \citet{ai2024active_21} introduced a logic-based active learning framework that encodes metabolic knowledge as interpretable datalog programs and applies compression-based scoring to guide experiment selection in genome-scale metabolic networks, with a companion journal article~\citep{ai2025boolean_42} providing theoretical guarantees on sample complexity. A complementary strand operates on logic models with domain-specific biological focus: as a secondary contribution, \citet{chen2025applying_65} used simulated perturbations across a pool of 48 competing logic models to select IL-6 as the perturbation to test, measured cAMP in macrophages after an indirect IL-6 challenge, and used the transient response to discard four of the 48 models. Both strands illustrate how structured knowledge representations support transparent hypothesis pruning and cost-aware experimental planning; the logic-based framework also contributes to Hypothesis Validation through systematic elimination of candidate hypotheses, and \citet{chen2025applying_65}, whose primary goal is Hypothesis Generation, generates its regulatory model with language-model-assisted gap filling. Beyond these two strands, \citet{jung2023machine_96} contributes to experiment selection as a secondary aim, coupling autonomous path sampling with symbolic regression to direct the sampling of rare molecular self-organization events. The third primary work in this family, \citet{desai2025autoscilab_82}, coupled active experiment selection with a physics-informed latent representation and an equation learner that returns the governing relationship in symbolic form; the nanophotonics results are obtained on a neural-network surrogate of the experiment, with a proof-of-concept closed-loop run on the physical setup.

In contrast, \textit{Data-driven and Attribution-based methods} optimize experiment selection without explicit symbolic models. \citet{campos2025simple_38} proposed a model-agnostic framework combining regression-based trend estimation, Gaussian Process uncertainty modeling, and active acquisition strategies, reducing, in simulation, the number of measurements needed for marine microbiology growth optimization, which suggests that cost-effective experimental planning does not always require symbolic knowledge. \citet{radford2025_66} closed the loop in the laboratory: Bayesian acquisition functions designed antibody formulations that a liquid-handling robot prepared and measured over two rounds, with SHAP explaining the surrogate models. One work whose primary goal lies elsewhere also contributes here: \citet{etheredge2021decontextualized_1} developed disentangled latent representations that support virtual evolution experiments performed directly on the latent space, contributing to Hypothesis Validation while addressing the challenge of experiment and sample selection.

Despite methodological diversity, the works in this category share common limitations. Among the five primary works, with the exception of \citet{radford2025_66}, whose model-designed formulations were prepared and measured in an automated laboratory, and a proof-of-concept run by \citet{desai2025autoscilab_82}, validation is conducted in computational or semi-controlled settings rather than fully integrated wet-lab workflows with realistic operational constraints. Scalability to high-dimensional, genuinely multi-objective experimental spaces remains insufficiently explored. Most critically, mechanisms for meaningful human auditing and intervention are not yet systematically developed; the scientist's role in supervising, interpreting, and redirecting the experimental trajectory remains underspecified. This highlights an open challenge for discovery-oriented XAI more broadly: not only to reduce experimental burden, but to provide transparent and interactive decision-support systems where algorithmic recommendations and expert judgment operate as complementary components rather than isolated processes.

\section{Discussion}
\label{sec:discussion}

\subsection{Principal Findings}

\begin{figure}[htb!]
    \centering
    \includegraphics[width=\linewidth]{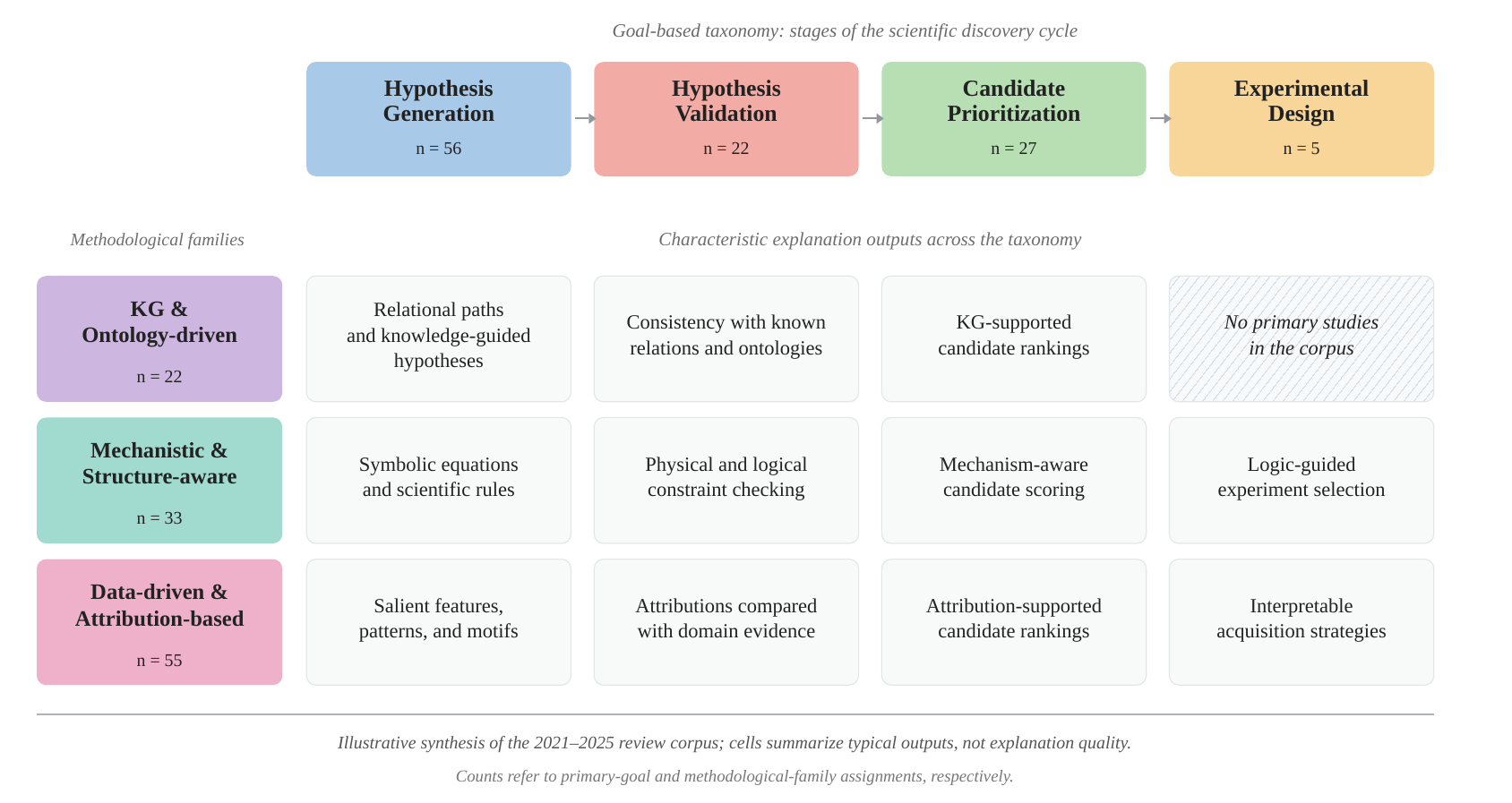}
    \Description{Matrix of the four discovery goals by the three methodological families, with representative explanation approaches in each cell.}
    \caption{Cross-taxonomy synthesis of XAI approaches for scientific discovery. The matrix illustrates representative explanation approaches at the intersection of the four scientific discovery goals and three methodological families, highlighting how different methodological families contribute to scientific inquiry.}
    \label{fig:taxonomy_synthesis}
\end{figure}

Research effort is concentrated at the hypothesis-forming front of the discovery cycle (RQ1). Hypothesis Generation is the primary goal of 56 of the 110 works (51\%), while Experimental Design accounts for only five (5\%) and attracts no KG and Ontology-driven methods (Figures~\ref{fig:taxonomy}, \ref{fig:dist}, and~\ref{fig:familygoal}). Hypothesis Validation, though common, appears about as often as a secondary contribution (24) as a primary one (22), usually arising as a by-product of generation or prioritization. In this corpus, most work proposes mechanisms or ranks candidates; validation mostly checks consistency with what is known, and few works design or run the experiments that would test new claims.

The three methodological families recur throughout the cycle, but their balance shifts from one stage to the next (RQ2; Figure~\ref{fig:familygoal}). Data-driven and Attribution-based methods are the most common family overall (55 works, 50\%) and lead every goal except the small Experimental Design set, most markedly Hypothesis Validation (14 of 22). KG and Ontology-driven methods (22) concentrate in Hypothesis Generation and Candidate Prioritization, where curated networks and ontologies support relational reasoning, and are absent from Experimental Design. Mechanistic and Structure-aware methods (33) are most numerous in Hypothesis Generation (20) and supply three of the five Experimental Design works.

The methodological families also differ in the forms of explanation they typically produce (RQ3). Figure~\ref{fig:taxonomy_synthesis} summarizes the characteristic explanation approaches at the intersection of the two taxonomy dimensions. Data-driven and Attribution-based approaches frequently yield feature attributions, saliency maps, or interpretable learned representations. KG and Ontology-driven approaches commonly produce relational paths or explanations expressed through domain concepts, while Mechanistic and Structure-aware methods often yield symbolic equations, rules, or models constrained by scientific principles. In some cases, approaches may combine different representations and produce explanations in multiple forms. In the coded corpus, feature attribution is the artifact of 44 of the 55 Data-driven works and a knowledge-graph path or subgraph that of 16 of the 22 KG and Ontology-driven works, while Mechanistic and Structure-aware works split between equations or symbolic forms (14 of 33) and networks or modules (9). The contrast between these forms shows why explanation for scientific discovery asks more of a model than explanation for trust~\citep{duran2021dissecting}: an attribution score can make a prediction inspectable without saying why or through what mechanism it holds. Because the family definitions name each family's typical techniques, this correspondence is partly expected; the more telling cases are those in which the two come apart: ten of the 53 works that embed a structured representation still explain by feature attribution, as when attributions are computed over the pathways of a pathway-masked network~\citep{gavriilidis2025apnet_39} or over pathway-enrichment features~\citep{tang2021explainable_69}. Whether attribution-style explanations suffice for a given scientific purpose is a question the surveyed works themselves rarely evaluate.


Crucially, the form of an explanation should not be confused with its scientific validity. A relational path may connect scientifically meaningful entities without establishing that the relationships are causal, just as an interpretable equation may fit observed data without representing the true governing mechanism. Conversely, attribution-based explanations may provide valuable starting points for scientific investigation when the resulting interpretations are subjected to appropriate validation. The relevant distinction is therefore not simply between explanations that identify important features and those that express mechanisms, but between what an explanation makes interpretable and what scientific evidence supports the conclusions drawn from it. Our analysis characterizes the former while examining the latter through the validation practices reported in the surveyed literature.

The kind of structured knowledge also changes across the cycle. Methods that embed an explicit structured representation make up roughly half of the works in every goal (45\% in Generation, 45\% in Validation, 56\% in Prioritization, and three of the five in Experimental Design), but in Experimental Design that structure is a logic program over a curated metabolic model or a set of physical constraints, and no KG and Ontology-driven method addresses the stage. Knowledge graphs and ontologies thus inform generation, validation, and prioritization, but in this corpus not the choice of experiments.

Reading the corpus across goals also reveals substantial
variation in the scientific evidence supporting
explanation-derived claims. This assessment is distinct
from evaluating explanation faithfulness, which concerns
whether an explanation accurately reflects the model's
behavior rather than whether the scientific interpretation
is correct. The large majority of works establish their explanations \emph{retrospectively}, by checking that attributed features, inferred links, or discovered equations agree with knowledge already in the literature or with held-out labels. \emph{Expert assessment}, in which domain specialists judge explanations or explanation-supported predictions against stated criteria, such as plausibility, relevance, or usefulness, is reported by five works. In three, the raters were not authors of the paper~\citep{huang2024foundation_80, nunesRewarding2025_57, wellawatte2025human_49}, and in two of these they were small panels of graduates or graduate students; the other two do not report whether the raters were independent of the authors~\citep{ofer2025interfeat_68, stork2023explainable_78}. Three further works reported only informal or author-team expert inspection, which we code as retrospective~\citep{hu2026enhancing_27, schatz2021explaining_86, floricel2021thalis_4}. Such assessments measure how experts judge the explanations or the hypotheses they support, a different kind of evidence from retrospective consistency and not necessarily a stronger one. Only nine of the 110 works report \emph{prospective experimental validation}, in which a generated hypothesis or prioritized candidate is tested at the bench: through laboratory experiments~\citep{liao2023deciphering_16, wong2024discovery_93, wu2024towards_31, ingolfsson2022machine_10, chen2025applying_65, qian2025exploring_91}, the synthesis of predicted materials~\citep{fujii2023discovery_97, tao2023discovery_103}, or an animal model~\citep{estebanmedina2024the_109}. Three further works operate in a closed loop, in which experimental results feed back into the method over iterative rounds~\citep{youn2022knowledge_9, radford2025_66, desai2025autoscilab_82}. Importantly, experimental confirmation of a predicted
candidate or hypothesis does not necessarily validate every
component of its associated explanation, nor does it establish
that the explanation faithfully reflects the underlying model. These different types of evidence, ranging from retrospective consistency through expert plausibility to prospective confirmation, show a body of work rich in explanations that agree with what is already known and comparatively poor in explanation-derived claims tested against what is not. Such tests are the evidence a scientist would need to treat a claim as a discovery rather than a plausible account.

\subsection{Recent Developments and Implications for the Taxonomy}

Recent developments in AI for scientific discovery illustrate the continued applicability of the proposed taxonomy beyond its 2021--2025 evidence base, spanning all three methodological families and four discovery goals. Examples from 2026 include KG and Ontology-driven approaches for Hypothesis Generation, Candidate Prioritization, and Hypothesis Validation~\citep{perdomo2026generating,okonkwo2026hypokg}; Mechanistic and Structure-aware methods for physical law discovery and interpretable experimental planning~\citep{xia2026data,lai2026chemistry}; and Data-driven and Attribution-based approaches for catalyst prioritization and experimental optimization~\citep{vassilev2026explainable,rankovic2026large}. Together, these works illustrate how the taxonomy accommodates emerging methods across all four discovery goals, providing a consistent framework for characterizing their contributions to scientific inquiry.

A prominent parallel development is the emergence of agentic systems that integrate multiple stages of scientific inquiry. Co-Scientist~\citep{gottweis2026accelerating} combines literature-grounded hypothesis generation with iterative critique, ranking, and experimental planning, while Robin~\citep{ghareeb2026multi} integrates hypothesis generation, experimental data analysis, and subsequent hypothesis refinement within a biological discovery workflow. These systems further illustrate the relevance of the four discovery goals, demonstrating how agentic approaches can integrate hypothesis generation, validation, candidate prioritization, and experimental design within unified scientific discovery workflows. However, the ability to produce research plans, literature summaries, or reasoning traces does not necessarily imply that a system provides faithful explanations of its decisions or scientifically grounded explanations of the phenomena under investigation.  Recent advances in AI-assisted mathematical discovery, although outside the scope of this survey, further illustrate this distinction: even when AI-generated results can be verified as correct, explainability remains relevant to human understanding and scientific progress~\citep{tao2026can}.

\subsection{Open Challenges and Future Directions}
Each of the preceding goal sections closed by noting the limitations specific to that stage of the discovery cycle. Read together, those observations are not four separate lists but one: the same weaknesses recur across the cycle. Eight gaps emerge from the 110 reviewed works.

\begin{enumerate}

\item \textbf{Validation is retrospective, and prospective testing is rare.} Across the corpus, 92 of the 110 works establish their explanations by checking consistency with knowledge that is already established, through literature comparison, pathway enrichment, or agreement with known mechanisms. Only nine report prospective experimental validation, three operate in a closed loop, five rest on expert assessment, and one offers only illustrative examples. The goal sections above point the same way, from the scarcity of prospectively evaluated hypotheses in Hypothesis Generation to the reliance on retrospective evaluation against known labels in Candidate Prioritization. The practical discovery yield of these methods is therefore rarely measured.

\item \textbf{Attribution is often read as mechanism.} Feature importance scores, attention weights, and gradient-based methods identify which features influence a prediction, but not the regulatory logic, causal structure, or mechanistic pathway that would constitute scientific understanding. Even in knowledge-graph-based systems, explanations frequently default to shortest-path extraction or neighborhood aggregation, with limited incorporation of domain reasoning constraints. Few works model intervention or counterfactuals, yet scientific explanation is ultimately causal~\citep{pearl2009causality}: without explicit causal assumptions, both attribution-based and path-based explanations identify associations that need not survive experimental perturbation. The gap manifests differently at each stage, as underdetermination of generated hypotheses, association without causation in validation, and opaque ranking criteria in prioritization, but the underlying issue is shared: such explanations make the model transparent without establishing the mechanism.

\item \textbf{Knowledge graphs are mined for paths rather than used for constrained reasoning.} Where knowledge graphs are used, they most often supply paths, embeddings, or similarity measures, and their structural properties are rarely interrogated. Our integration-point coding records only that the 22 KG and Ontology-driven works reason over curated knowledge, not how deeply; in 16 of them the explanation is an extracted path or subgraph. Biomedical knowledge graphs are themselves biased, favoring well-studied entities, high-degree nodes, and frequently curated relationships~\citep{reynolds2021accelerating}, and annotation incompleteness, heterogeneous ontology granularity, and publication bias further shape their topology. Few approaches analyze or mitigate this bias, which leaves open whether an explanation reveals genuine mechanistic insight or reproduces existing research emphasis.

\item \textbf{Knowledge graphs and ontologies are absent from experiment planning.} KG and Ontology-driven methods account for 10 of the 56 works whose primary goal is Hypothesis Generation, 4 of the 22 in Hypothesis Validation, and 8 of the 27 in Candidate Prioritization, but none of the five in Experimental Design. Just over half of the corpus, 57 of 110 works, embeds no explicit structured representation, a share that ranges from 40\% in Experimental Design to 55\% in Hypothesis Generation, and the structure that Experimental Design works do embed is a logic program over a curated metabolic model or a set of physical constraints; knowledge graphs and ontologies could constrain the choice of experiments in the same way.

\item \textbf{There is no shared criterion for a scientifically meaningful explanation.} Validation strategies range from predictive performance metrics to retrospective literature comparison and limited expert assessment, and explicit criteria for explanatory quality remain underspecified~\citep{nauta2023anecdotal}. Properties such as mechanistic depth, explanatory scope, integration with domain constraints, bias awareness, and the capacity to guide an experiment are seldom formalized and rarely measured; the closest are three of the five expert-assessed works, whose experts rate the explanations themselves, on an overall quality scale or against criteria such as plausibility, relevance, and usefulness~\citep{stork2023explainable_78, wellawatte2025human_49, nunesRewarding2025_57}, an approach recently extended to relevance, completeness, and validity~\citep{nunes2026eswc}. Without shared criteria, methods cannot be compared on the dimension they claim to advance.

\item \textbf{Constrained search spaces bias discovery toward what is already known.} Curated equation libraries, predefined motif sets, existing knowledge graphs, and domain-specific feature spaces all bound the space of expressible hypotheses. Combined with the structural bias described above, this tends to yield hypotheses that extend prior knowledge rather than depart from it, and it systematically disfavors underexplored regions of the scientific landscape.

\item \textbf{Expert heterogeneity is not modeled.} Scientists differ in what they find explanatory: some weight mechanistic coherence, others the statistical strength of the evidence, and others experimental actionability. Few systems account for this diversity, and fixed explanation formats implicitly assume a homogeneous audience. This can result in explanations that are at once too detailed for one reader and too shallow for another.

\item \textbf{Explanations are static outputs rather than objects in a workflow.} Explanations are typically delivered as the end product of a pipeline, and inspecting them often requires executing the model directly. Dedicated interfaces for visualizing, filtering, and contextualizing explanation subgraphs are rare, human oversight of experiment selection remains underspecified, and practical concerns such as integration with laboratory workflows, the cost-benefit of experimental screening, and the curation burden of knowledge-graph construction are largely unaddressed.

\end{enumerate}

Collectively, these gaps suggest that explainability in scientific discovery remains largely model-centric rather than knowledge-centric. Existing approaches advance transparency and interpretability, yet often fall short of generating scientifically meaningful, mechanistically grounded, and bias-aware explanations tailored to diverse expert needs.

These gaps also mark where progress is most needed. The two sparsest areas of the corpus, prospective experimental validation and KG and Ontology-driven \textit{Experimental Design}, invite methods that bring ontologies, knowledge graphs, and causal reasoning to bear on testing and experiment planning rather than only on generation; logic-based active learning that selects experiments to refute candidate hypotheses~\citep{ai2025boolean_42} and language-model-assisted gap filling in regulatory models~\citep{chen2025applying_65} are early steps. Addressing the causality gap will require explanations built on intervention and counterfactual reasoning rather than attribution alone, and addressing the evaluation gap will require shared benchmarks and criteria for explanation quality, backed by prospective experimental validation so that discovery yield is measured rather than assumed. Reducing research bias calls for knowledge representations and relevance measures that down-weight over-studied hub entities~\citep{nunesRewarding2025_57}. Finally, making explanations genuinely useful to scientists will mean expert-adaptive, interactive systems embedded in real workflows, so that an explanation functions as part of the discovery process rather than a fixed end product.

\subsection{Limitations of This Review}
Several limitations qualify these conclusions. Although the search spanned four bibliographic databases and backward citation searching, it remained query-based and was restricted to English-language work first made public between 2021 and 2025 that was open access or accessible through institutional agreements; forward citation searching was not performed. Assigning each study a primary goal, an optional secondary goal, and a methodological family involves interpretive judgment, and works that combine elements of more than one family or contribute to several goals are necessarily simplified by a single-label classification. The pronounced concentration in the life sciences (83 of 110) partly reflects the field, but may also reflect our query terms, so the survey speaks most confidently about the life sciences and more tentatively about the physical sciences. The small number of Experimental Design works also reflects our inclusion criteria: experiment-selection methods that do not present interpretability as part of their contribution, such as much of the work on Bayesian optimization and self-driving laboratories, fall outside the scope of this review. Finally, the corpus includes preprints, trading currency against the assurance of peer review.

\section{Conclusion}
\label{sec:conclusion}
This survey examined how explainable AI is used across the scientific discovery cycle in the natural sciences, organizing 110 works first made public between 2021 and 2025 by their role in that cycle and by how they use structured domain knowledge. Read together, the corpus describes a field that is strong at using interpretable models to \emph{propose} mechanisms, yet still thin where the discovery loop is closed: testing explanation-derived claims prospectively, reasoning causally, and designing experiments. Knowledge graphs and ontologies are used mainly as sources of paths and are absent from experiment planning. Attribution remains the most common form of explanation; it reports which inputs matter, and only further validation can show whether they reflect a mechanism. The reframing we propose, from explanation for trust to explanation for discovery, will require methods that are knowledge-grounded, causal, and evaluated against what scientists actually need from an explanation. As AI takes on a larger role in research~\citep{feng2026agentic, gottweis2026accelerating,roberts2026open}, treating explanation as a working part of scientific reasoning, rather than a post hoc justification, will be central to how far these systems can advance discovery.

\section*{Data Availability}
The coding scheme, the complete coded corpus, and the per-goal descriptive tables are provided in Appendices A to C, which form the electronic supplement, and the search queries are listed in Table~\ref{tab:queries_xai}. The raw search records and the scripts that generate the figures and the PRISMA diagram are available from the authors upon request.

\begin{acks}
This work was supported by FCT through the fellowship https://doi.org/10.54499/2023.00653.BD, and the LASIGE Research Unit, ref. UID/00408/2025. It was also partially supported by the KATY project, which has received funding from the European Union’s Horizon 2020 research and innovation program under grant agreement No 101017453, and by the CancerScan project, funded by the European Union’s Horizon Europe research and innovation program under grant agreement No 101186829.
\end{acks}

\bibliographystyle{ACM-Reference-Format}
\bibliography{biblio}

\newpage
\appendix
\setcounter{table}{0}
\renewcommand{\thetable}{S\arabic{table}}

\section{Coding scheme}
Each of the 110 included works was coded along two primary axes and four descriptive
dimensions, by reading its full text. The \emph{discovery goal} (primary, with an optional
secondary) places a work in the scientific discovery cycle: Hypothesis Generation (HG),
Hypothesis Validation (HV), Candidate Prioritization (CP), or Experimental Design (ED). The
\emph{methodological family} distinguishes approaches by the main way in which scientific knowledge informs the
explanation: KG and Ontology-driven (KG), Mechanistic and Structure-aware (Mech.), or Data-driven
and Attribution-based (Data-dr.).

Four further dimensions refine the analysis. The \emph{explanation artifact} is the form the
explanation takes: feature attribution; a knowledge-graph path or subgraph; an equation or
symbolic form; a rule or logic program; a network or module; a concept; or an experimental
policy. The \emph{knowledge-integration point} records where domain knowledge enters the method: reasoning over curated knowledge, a model constraint or architecture, or a structured input; post hoc attribution is recorded when no domain knowledge is built into the model and the explanation is read from the trained model, by attribution or by inspecting its rules, modules, or coefficients, even if curated resources are used elsewhere in the pipeline. The \emph{structure} field records the specific structured representation embedded in the
model, where present (for example, a knowledge graph, pathway, regulatory network, or physical
constraint), and a dash otherwise. The \emph{validation} field records the evidence reported, as the highest of: an illustrative example, when the explanation is shown only on worked examples; retrospective consistency with known knowledge or held-out data, which includes experiments run only on simulators or surrogate models; prospective experimental validation; and closed-loop deployment. Expert assessment, when present, is recorded in place of retrospective consistency, as a different kind of evidence that is not necessarily stronger; a prospective or closed-loop test takes precedence over it. A work is coded as \emph{expert} when it describes an evaluation in which domain specialists judge a stated set of its explanations or explanation-supported predictions against stated criteria and reports the outcome, with informal inspections and judgments made only by members of the author team coded as retrospective, as \emph{prospective} when its authors report new laboratory experiments or measurements that test a hypothesis or candidate produced by the method, and as \emph{closed-loop} when experimental results are fed back into the method over iterative rounds in a real laboratory, including proof-of-concept runs on the physical experiment. Coding was carried out by the authors, and the prospective and closed-loop codes were confirmed by a second full-text reading.

\section{Complete coded corpus}
Table~\ref{tab:s_corpus} lists all 110 works with their full coding.

\footnotesize
\setlength{\tabcolsep}{4pt}
\begin{longtable}{@{}p{2.7cm}p{1.5cm}p{0.9cm}p{2.6cm}p{2.9cm}p{1.7cm}@{}}
\caption{Complete coded corpus of the 110 surveyed works. Goal lists the primary goal with any
secondary goal in parentheses. Family: KG = KG and Ontology-driven; Mech.\ = Mechanistic and
Structure-aware; Data-dr.\ = Data-driven and Attribution-based.}\label{tab:s_corpus}\\
\toprule
\textbf{Work} & \textbf{Goal} & \textbf{Fam.} & \textbf{Explanation artifact} & \textbf{Knowledge-integration point} & \textbf{Validation} \\
\midrule
\endfirsthead
\toprule
\textbf{Work} & \textbf{Goal} & \textbf{Fam.} & \textbf{Explanation artifact} & \textbf{Knowledge-integration point} & \textbf{Validation} \\
\midrule
\endhead
\bottomrule
\endfoot
\citet{etheredge2021decontextualized_1} & HV (ED) & Data-dr. & Feature attribution & Post hoc attribution & Retrospective \\
\citet{herath2021genetic_2} & HG (HV) & Mech. & Equation / symbolic & Model constraint / architecture & Retrospective \\
\citet{friederich2021scientific_3} & HG (HV) & Data-dr. & Rule / logic & Post hoc attribution & Retrospective \\
\citet{floricel2021thalis_4} & HG & Data-dr. & Rule / logic & Post hoc attribution & Retrospective \\
\citet{dai2021attention_5} & CP (HG) & Data-dr. & Feature attribution & Post hoc attribution & Retrospective \\
\citet{choi2022beyond_6} & HG & Data-dr. & Feature attribution & Post hoc attribution & Retrospective \\
\citet{mohapatra2022chemistry_7} & CP & Data-dr. & Feature attribution & Post hoc attribution & Retrospective \\
\citet{youn2022knowledge_9} & CP (HG) & KG & KG path / subgraph & Reasoning over curated knowledge & Closed-loop \\
\citet{ingolfsson2022machine_10} & HG (HV) & Mech. & Feature attribution & Model constraint / architecture & Prospective \\
\citet{wang2023knowledge_11} & HG (CP) & KG & KG path / subgraph & Reasoning over curated knowledge & Retrospective \\
\citet{delavari2023artificial_13} & HG & Data-dr. & Feature attribution & Post hoc attribution & Retrospective \\
\citet{cornelio2023combining_14} & HG (HV) & Mech. & Equation / symbolic & Model constraint / architecture & Retrospective \\
\citet{waury2023deciphering_15} & CP & Data-dr. & Feature attribution & Post hoc attribution & Retrospective \\
\citet{liao2023deciphering_16} & HG & Mech. & Feature attribution & Model constraint / architecture & Prospective \\
\citet{sousa2023explainable_17} & HG & KG & KG path / subgraph & Reasoning over curated knowledge & Retrospective \\
\citet{becker2023predicting_18} & HG & Mech. & Equation / symbolic & Model constraint / architecture & Retrospective \\
\citet{janizek2023uncovering_19} & HG & Data-dr. & Feature attribution & Post hoc attribution & Retrospective \\
\citet{alam2023functional_20} & HG (HV) & Mech. & Network / module & Structured input & Retrospective \\
\citet{ai2024active_21} & ED (HV) & Mech. & Experimental policy & Model constraint / architecture & Retrospective \\
\citet{choi2024explainable_22} & HG & Data-dr. & Feature attribution & Post hoc attribution & Retrospective \\
\citet{seal2024pixels_23} & HG (HV) & Data-dr. & Feature attribution & Post hoc attribution & Retrospective \\
\citet{bradshaw2024hypothesis_24} & HG (CP) & KG & KG path / subgraph & Reasoning over curated knowledge & Retrospective \\
\citet{srinivasan2024identification_25} & HG & Data-dr. & Network / module & Post hoc attribution & Retrospective \\
\citet{geraci2024machine_26} & HG (CP) & KG & Network / module & Reasoning over curated knowledge & Retrospective \\
\citet{hu2026enhancing_27} & CP (HV) & KG & KG path / subgraph & Reasoning over curated knowledge & Retrospective \\
\citet{rodriguez2024physics_28} & HG (HV) & Mech. & Equation / symbolic & Model constraint / architecture & Retrospective \\
\citet{croydon2024repeated_29} & HG & Data-dr. & Rule / logic & Post hoc attribution & Retrospective \\
\citet{grayeli2024symbolic_30} & HG & Mech. & Equation / symbolic & Model constraint / architecture & Retrospective \\
\citet{wu2024towards_31} & CP & Mech. & Feature attribution & Structured input & Prospective \\
\citet{wander2024using_33} & HG & Mech. & Network / module & Model constraint / architecture & Retrospective \\
\citet{seal2024insights_34} & CP (HG) & Data-dr. & Feature attribution & Post hoc attribution & Retrospective \\
\citet{kacprzyk2024shape_35} & HG (HV) & Mech. & Equation / symbolic & Model constraint / architecture & Retrospective \\
\citet{sharma2024whalelm_36} & HG (HV) & Data-dr. & Feature attribution & Post hoc attribution & Retrospective \\
\citet{perez2024modeling_37} & HV & Mech. & Equation / symbolic & Model constraint / architecture & Retrospective \\
\citet{campos2025simple_38} & ED & Data-dr. & Experimental policy & Post hoc attribution & Retrospective \\
\citet{gavriilidis2025apnet_39} & HG (HV) & Mech. & Feature attribution & Model constraint / architecture & Retrospective \\
\citet{hu2025automating_40} & HG (CP) & Data-dr. & Feature attribution & Post hoc attribution & Retrospective \\
\citet{strudwick2025autoxai4omics_41} & HV (CP) & Data-dr. & Feature attribution & Post hoc attribution & Retrospective \\
\citet{ai2025boolean_42} & ED (HV) & Mech. & Experimental policy & Model constraint / architecture & Retrospective \\
\citet{luo2025deca_44} & HV & Data-dr. & Feature attribution & Post hoc attribution & Retrospective \\
\citet{xie20252_46} & CP & Data-dr. & Feature attribution & Post hoc attribution & Retrospective \\
\citet{hardstone2025extension_48} & HG & Data-dr. & Feature attribution & Post hoc attribution & Retrospective \\
\citet{wellawatte2025human_49} & HG & Data-dr. & Feature attribution & Post hoc attribution & Expert \\
\citet{kuligowski2025interpretation_50} & HG & KG & Network / module & Reasoning over curated knowledge & Retrospective \\
\citet{taskin2026knowledge_51} & HV & Mech. & Equation / symbolic & Model constraint / architecture & Retrospective \\
\citet{zheng2025large_52} & HV & Data-dr. & Rule / logic & Post hoc attribution & Retrospective \\
\citet{wu2026machine_53} & HV & Data-dr. & Feature attribution & Post hoc attribution & Retrospective \\
\citet{lichtarge2025metabolink_54} & HG & Data-dr. & Network / module & Post hoc attribution & Retrospective \\
\citet{ayensa2025predicting_55} & HG & Mech. & Equation / symbolic & Model constraint / architecture & Retrospective \\
\citet{zhang2025predicting_56} & HV (HG) & Data-dr. & Feature attribution & Post hoc attribution & Retrospective \\
\citet{nunesRewarding2025_57} & HV & KG & KG path / subgraph & Reasoning over curated knowledge & Expert \\
\citet{lee2025prediction_58} & HV & Data-dr. & Feature attribution & Structured input & Retrospective \\
\citet{martini2025switchtfi_59} & HG & Mech. & Network / module & Structured input & Retrospective \\
\citet{kang2025temporal_60} & HG & Mech. & Equation / symbolic & Model constraint / architecture & Illustrative \\
\citet{libert2025mathematical_61} & HG (HV) & Data-dr. & Feature attribution & Post hoc attribution & Retrospective \\
\citet{di2025brieflow_62} & HG & Data-dr. & Network / module & Post hoc attribution & Retrospective \\
\citet{yasrab2025decoding_63} & HV & Data-dr. & Feature attribution & Post hoc attribution & Retrospective \\
\citet{shao2025med_64} & HV & Data-dr. & Feature attribution & Post hoc attribution & Retrospective \\
\citet{chen2025applying_65} & HG (ED) & Mech. & Rule / logic & Model constraint / architecture & Prospective \\
\citet{radford2025_66} & ED (CP) & Data-dr. & Feature attribution & Post hoc attribution & Closed-loop \\
\citet{zhang2025bioscientist_67} & HG (CP) & KG & KG path / subgraph & Reasoning over curated knowledge & Retrospective \\
\citet{ofer2025interfeat_68} & HG & KG & Feature attribution & Reasoning over curated knowledge & Expert \\
\citet{tang2021explainable_69} & CP (HV) & Data-dr. & Feature attribution & Structured input & Retrospective \\
\citet{greene2021new_70} & HG (HV) & Data-dr. & Feature attribution & Post hoc attribution & Retrospective \\
\citet{sun2024interpretable_71} & CP (HV) & Data-dr. & Feature attribution & Post hoc attribution & Retrospective \\
\citet{mieth2021deepcombi_72} & HG (CP) & Data-dr. & Feature attribution & Post hoc attribution & Retrospective \\
\citet{keyl2023single_73} & HG & Data-dr. & Network / module & Post hoc attribution & Retrospective \\
\citet{carrieri2021explainable_74} & HG (HV) & Data-dr. & Feature attribution & Post hoc attribution & Retrospective \\
\citet{wang2021interhg_75} & HG & KG & Concept & Reasoning over curated knowledge & Retrospective \\
\citet{pelletier2024explainable_76} & HG (CP) & KG & KG path / subgraph & Reasoning over curated knowledge & Retrospective \\
\citet{flaschel2021unsupervised_77} & HG & Mech. & Equation / symbolic & Model constraint / architecture & Retrospective \\
\citet{stork2023explainable_78} & CP (HG) & KG & KG path / subgraph & Reasoning over curated knowledge & Expert \\
\citet{wu2023chemistry_79} & HV & Data-dr. & Feature attribution & Post hoc attribution & Retrospective \\
\citet{huang2024foundation_80} & CP & KG & KG path / subgraph & Reasoning over curated knowledge & Expert \\
\citet{ma2023kgml_81} & CP (HG) & KG & KG path / subgraph & Reasoning over curated knowledge & Retrospective \\
\citet{desai2025autoscilab_82} & ED & Mech. & Equation / symbolic & Model constraint / architecture & Closed-loop \\
\citet{proietti2024explainable_83} & HV & Mech. & Concept & Model constraint / architecture & Retrospective \\
\citet{yang2022deep_84} & CP (HV) & KG & KG path / subgraph & Reasoning over curated knowledge & Retrospective \\
\citet{gurbuz2022knowledge_85} & CP (HV) & KG & KG path / subgraph & Reasoning over curated knowledge & Retrospective \\
\citet{schatz2021explaining_86} & HV (HG) & KG & KG path / subgraph & Reasoning over curated knowledge & Retrospective \\
\citet{xu2022interpretable_87} & HG (CP) & KG & Network / module & Reasoning over curated knowledge & Retrospective \\
\citet{kim2025expdrug_88} & CP (HV) & KG & Feature attribution & Reasoning over curated knowledge & Retrospective \\
\citet{liu2021transynergy_89} & HV (CP) & Mech. & Network / module & Structured input & Retrospective \\
\citet{xi2025a_90} & CP (HG) & Mech. & Network / module & Model constraint / architecture & Retrospective \\
\citet{qian2025exploring_91} & HG (HV) & Mech. & Network / module & Model constraint / architecture & Prospective \\
\citet{jin2021ecmarker_92} & HG (HV) & Data-dr. & Network / module & Post hoc attribution & Retrospective \\
\citet{wong2024discovery_93} & HG (CP) & Data-dr. & Feature attribution & Post hoc attribution & Prospective \\
\citet{mongia2022an_94} & HV & Data-dr. & Feature attribution & Structured input & Retrospective \\
\citet{patel2025retrieve_95} & CP (HV) & Data-dr. & Feature attribution & Post hoc attribution & Retrospective \\
\citet{jung2023machine_96} & HG (ED) & Mech. & Equation / symbolic & Model constraint / architecture & Retrospective \\
\citet{fujii2023discovery_97} & CP (HG) & Data-dr. & Feature attribution & Post hoc attribution & Prospective \\
\citet{iyer2025interpretable_98} & HG & Mech. & Equation / symbolic & Model constraint / architecture & Retrospective \\
\citet{chen2023md_99} & CP (HG) & Mech. & Rule / logic & Model constraint / architecture & Retrospective \\
\citet{teng2024interpretable_100} & HV & Data-dr. & Feature attribution & Post hoc attribution & Retrospective \\
\citet{sun2025explainable_101} & HG & Data-dr. & Feature attribution & Post hoc attribution & Retrospective \\
\citet{nunes2024drug_102} & HV & KG & KG path / subgraph & Reasoning over curated knowledge & Retrospective \\
\citet{tao2023discovery_103} & CP & Data-dr. & Feature attribution & Post hoc attribution & Prospective \\
\citet{baliyan2025machine_104} & HG & Data-dr. & Feature attribution & Post hoc attribution & Retrospective \\
\citet{zhang2024prompt_105} & HV (HG) & KG & KG path / subgraph & Reasoning over curated knowledge & Retrospective \\
\citet{wei2023total_106} & CP (HG) & Mech. & Network / module & Reasoning over curated knowledge & Retrospective \\
\citet{wen2023revealing_107} & HG & Data-dr. & Feature attribution & Post hoc attribution & Retrospective \\
\citet{contino2025unveiling_108} & HV (HG) & Data-dr. & Feature attribution & Post hoc attribution & Retrospective \\
\citet{estebanmedina2024the_109} & CP (HG) & Mech. & Feature attribution & Model constraint / architecture & Prospective \\
\citet{narganescarln2023a_110} & CP & Data-dr. & Feature attribution & Post hoc attribution & Retrospective \\
\citet{oubounyt2023de_111} & HG & Mech. & Network / module & Model constraint / architecture & Retrospective \\
\citet{he2025sckan_112} & HG (CP) & Data-dr. & Network / module & Post hoc attribution & Retrospective \\
\citet{yang2024a_113} & CP & Data-dr. & Feature attribution & Post hoc attribution & Retrospective \\
\citet{papp2024network_114} & CP (HG) & Mech. & Network / module & Model constraint / architecture & Retrospective \\
\citet{urban2023precious1gpt_115} & CP (HG) & Data-dr. & Feature attribution & Post hoc attribution & Retrospective \\
\citet{wang2025drug_116} & HV & Data-dr. & Feature attribution & Post hoc attribution & Retrospective \\
\end{longtable}
\normalsize

\section{Per-goal descriptive corpus}
Tables~\ref{tab:hypothesis_generation}--\ref{tab:experimental_design} give the per-study detail behind the coded corpus of Table~\ref{tab:s_corpus}: each work appears under its primary discovery goal and, where it has one, under its secondary goal, with its domain, task, methodological family, a one-line summary, and the structured representation it embeds (if any). Years are those of the version of record, except for the works whose version of record is dated after 2025, which are listed by the year in which they first became public (Section~\ref{sec:methods}). A dagger ($^\dagger$) marks a goal that is a secondary contribution of the work.

{\footnotesize
\rowcolors{1}{white}{gray!12}
\begin{longtable}{
 >{\centering\arraybackslash}m{0.1\linewidth} 
 >{\centering\arraybackslash}m{0.14\linewidth}
 >{\centering\arraybackslash}m{0.13\linewidth} 
 >{\centering\arraybackslash}m{0.15\linewidth}
 >{\raggedright\arraybackslash}m{0.23\linewidth}
 >{\centering\arraybackslash}m{0.1\linewidth}
}
\caption{Publications categorized under Hypothesis Generation ordered by year. $^\dagger$ indicates works where Hypothesis Generation is a secondary goal.}
\label{tab:hypothesis_generation} \\

\toprule
 & Domain & Task & Method  & Summary & Structure \\
\midrule
\endfirsthead

\toprule
& Domain & Task & Method  & Summary & Structure \\
\midrule
\endhead

\bottomrule
\endfoot

\citeauthor{dai2021attention_5} \newline [2021]$^\dagger$
& Glycobiology 
& Glycan structure--function hypothesis
& Data-driven \& Attribution-based
& Attention-based glycan hypotheses & ---\\

\citeauthor{floricel2021thalis_4} \newline [2021] 
& Oncology 
& Symptom pattern mining
& Data-driven \& Attribution-based
& Association-rule mining + visual analytics & ---\\

\citeauthor{friederich2021scientific_3} \newline [2021] 
& Computational chemistry / Quantum optics 
& Structure--property rule extraction
& Data-driven \& Attribution-based
& Gradient boosting + rule extraction & ---\\

\citeauthor{greene2021new_70} \newline [2021]
& Cancer immunology
& Immunotherapy biomarker discovery
& Data-driven \& Attribution-based
& Interpretable cell-population discovery & ---\\

\citeauthor{mieth2021deepcombi_72} \newline [2021]
& Statistical genetics
& GWAS association discovery
& Data-driven \& Attribution-based
& LRP-nominated trait loci & ---\\

\citeauthor{carrieri2021explainable_74} \newline [2021]
& Skin microbiome
& Microbiome--phenotype discovery
& Data-driven \& Attribution-based
& Microbial-abundance attribution & ---\\

\citeauthor{wang2021interhg_75} \newline [2021]
& Biomedical informatics
& Literature-based discovery
& KG \& Ontology-driven
& Interpretable tensor factorization & Ontology \\

\citeauthor{flaschel2021unsupervised_77} \newline [2021]
& Computational mechanics
& Constitutive law discovery
& Mechanistic \& Structure-aware
& Sparse-regression hyperelastic laws & Physical constraints \\

\citeauthor{schatz2021explaining_86} \newline [2021]$^\dagger$
& Drug discovery
& Hypothesis fact-checking
& KG \& Ontology-driven
& KG-pattern hypothesis fact-checking & KG\\

\citeauthor{jin2021ecmarker_92} \newline [2021]
& Gene expression
& Biomarker \& mechanism discovery
& Data-driven \& Attribution-based
& Biomarkers + learned gene network & ---\\

\citeauthor{herath2021genetic_2} \newline [2021]
& Hydrology
& Rainfall--runoff model induction
& Mechanistic \& Structure-aware
& Theory-guided GP model induction & ---\\

\citeauthor{choi2022beyond_6} \newline [2022]
& Behavioral ecology 
& Interaction pattern discovery
& Data-driven \& Attribution-based
& Grad-CAM interaction discovery & ---\\

\citeauthor{ingolfsson2022machine_10} \newline [2022] 
& Structural biology 
& Lipid membrane organization
& Mechanistic \& Structure-aware
& ML lipid-fingerprint analysis & Molecular hierarchy \\

\citeauthor{youn2022knowledge_9} \newline [2022]$^\dagger$
& Microbiology 
& Resistance gene discovery
& KG \& Ontology-driven
& KG link prediction & KG \\

\citeauthor{xu2022interpretable_87} \newline [2022]
& Alzheimer's disease
& Pathobiology \& repurposing
& KG \& Ontology-driven
& Network-topology GWAS translation & Multi-omics network\\

\citeauthor{alam2023functional_20} \newline [2023]
& Gene regulation
& Regulatory relationship prediction
& Mechanistic \& Structure-aware
& Average motif-score representations & Known regulatory motifs\\

\citeauthor{becker2023predicting_18} \newline [2023] 
& Mathematical physics 
& ODE discovery
& Mechanistic \& Structure-aware
& Transformer symbolic ODE discovery & ---\\

\citeauthor{cornelio2023combining_14} \newline [2023] 
& Classical mechanics / Physical chemistry 
& Physical law discovery
& Mechanistic \& Structure-aware
& Symbolic regression + theorem proving & Formal logic \\

\citeauthor{delavari2023artificial_13} \newline [2023] 
& Ophthalmology 
& Retinal biomarker discovery
& Data-driven \& Attribution-based
& Explainability-guided CNN biomarkers & ---\\

\citeauthor{janizek2023uncovering_19} \newline [2023] 
& Pharmacogenomics 
& Drug synergy signature discovery
& Data-driven \& Attribution-based
& SHAP gene-signature discovery & ---\\

\citeauthor{liao2023deciphering_16} \newline [2023]
& Molecular biology
& RNA splicing logic
& Mechanistic \& Structure-aware
& Interpretable-by-design splicing network & Sequence--structure architecture\\

\citeauthor{sousa2023explainable_17} \newline [2023] 
& Biomedical informatics 
& PPI / Gene--disease association
& KG \& Ontology-driven
& Ontology KGE explanations & KG \& Ontology \\

\citeauthor{wang2023knowledge_11} \newline [2023]
& Cancer genomics 
& Gene function discovery
& KG \& Ontology-driven
& GO-fingerprint gene hypotheses & GO network \\

\citeauthor{keyl2023single_73} \newline [2023]
& Gene regulation
& Single-cell GRN inference
& Data-driven \& Attribution-based
& LRP per-cell GRNs & ---\\

\citeauthor{stork2023explainable_78} \newline [2023]$^\dagger$
& Drug repurposing
& Mechanistic path hypotheses
& KG \& Ontology-driven
& RL KG-traversal paths & KG \\

\citeauthor{ma2023kgml_81} \newline [2023]$^\dagger$
& Drug repurposing
& Mechanism-of-action paths
& KG \& Ontology-driven
& KG-ML mechanism paths & KG \\

\citeauthor{wei2023total_106} \newline [2023]$^\dagger$
& Network medicine
& Drug-target discovery
& Mechanistic \& Structure-aware
& Network-controllability drug targets & Cellular network\\

\citeauthor{wen2023revealing_107} \newline [2023]
& Alzheimer's detection
& Causal explanation
& Data-driven \& Attribution-based
& Causal linguistic-feature explanation & ---\\

\citeauthor{oubounyt2023de_111} \newline [2023]
& Single-cell genomics
& Regulatory-module discovery
& Mechanistic \& Structure-aware
& De-novo GRN-module reconstruction & Gene regulatory network\\

\citeauthor{urban2023precious1gpt_115} \newline [2023]$^\dagger$
& Aging biology
& Therapeutic-target discovery
& Data-driven \& Attribution-based
& Multimodal aging-clock targets & ---\\

\citeauthor{jung2023machine_96} \newline [2023]
& Molecular self-organization
& Mechanism discovery
& Mechanistic \& Structure-aware
& Path sampling + symbolic regression & Transition path theory\\

\citeauthor{fujii2023discovery_97} \newline [2023]$^\dagger$
& Solid-state ionics
& Materials discovery
& Data-driven \& Attribution-based
& Defect-chemistry interpretable ML & ---\\

\citeauthor{chen2023md_99} \newline [2023]$^\dagger$
& Cheminformatics / materials
& Property \& material discovery
& Mechanistic \& Structure-aware
& Mechanism-data-driven GNN & Theoretical mechanism model\\

\citeauthor{bradshaw2024hypothesis_24} \newline [2024]
& Rare disease genetics 
& Gene--phenotype association
& KG \& Ontology-driven
& Ontology network clustering & Ontology \& Network \\

\citeauthor{choi2024explainable_22} \newline [2024] 
& Nutritional epidemiology
& Dietary pattern discovery
& Data-driven \& Attribution-based
& LDA + TreeSHAP risk factors & ---\\

\citeauthor{croydon2024repeated_29} \newline [2024] 
& Developmental biology 
& Gene expression rule discovery
& Data-driven \& Attribution-based
& Decision-stump gene rules & ---\\

\citeauthor{geraci2024machine_26} \newline [2024] 
& Neurodegenerative disease 
& Therapeutic target discovery
& KG \& Ontology-driven
& Network patient stratification & Biological network \\

\citeauthor{grayeli2024symbolic_30} \newline [2024] 
& Theoretical physics 
& Equation discovery
& Mechanistic \& Structure-aware
& LLM-guided symbolic regression & ---\\

\citeauthor{kacprzyk2024shape_35} \newline [2024]
& Physics (benchmark equations)
& Functional form discovery
& Mechanistic \& Structure-aware
& Shape-arithmetic expressions & ---\\

\citeauthor{rodriguez2024physics_28} \newline [2024] 
& Quantum chemistry 
& Energy functional discovery
& Mechanistic \& Structure-aware
& Physics-informed functional discovery & Physical constraints \\

\citeauthor{seal2024insights_34} \newline [2024]$^\dagger$
& Drug discovery
& Structural alert hypothesis
& Data-driven \& Attribution-based
& Mined structural-alert hypotheses & ---\\

\citeauthor{sharma2024whalelm_36} \newline [2024] 
& Animal communication 
& Vocal repertoire analysis
& Data-driven \& Attribution-based
& Ablation-based sequence interpretability & ---\\

\citeauthor{srinivasan2024identification_25} \newline [2024]
& Chemical engineering
& Reaction network hypothesis generation
& Data-driven \& Attribution-based
& CNN functional groups + reaction templates & ---\\

\citeauthor{wander2024using_33} \newline [2024] 
& Limnology 
& Waterbody dynamics clustering
& Mechanistic \& Structure-aware
& Knowledge-guided clustering & Domain constraints \\

\citeauthor{zhang2024prompt_105} \newline [2024]$^\dagger$
& Cancer drug discovery
& Synthetic-lethality explanation
& KG \& Ontology-driven
& Prompt-based synthetic-lethality explanations & KG\\

\citeauthor{estebanmedina2024the_109} \newline [2024]$^\dagger$
& Retinitis pigmentosa
& Therapeutic-target discovery
& Mechanistic \& Structure-aware
& Mechanistic systems-biology + ML & Mechanistic signaling model\\

\citeauthor{papp2024network_114} \newline [2024]$^\dagger$
& Cancer pharmacology
& Combination \& biomarker discovery
& Mechanistic \& Structure-aware
& Network cancer-cell avatars & Signaling network\\

\citeauthor{wong2024discovery_93} \newline [2024]
& Antibiotics
& Structural-class discovery
& Data-driven \& Attribution-based
& Explainable GNN antibiotic class & ---\\

\citeauthor{seal2024pixels_23} \newline [2024]
& Toxicology
& Mechanism-of-action hypotheses
& Data-driven \& Attribution-based
& SHAP image-derived phenotype mapping & ---\\

\citeauthor{pelletier2024explainable_76} \newline [2025]
& Biomedicine (cardiology)
& Drug--disease hypothesis generation
& KG \& Ontology-driven
& RAG-LLM over biomedical KGs & KG \\

\citeauthor{ayensa2025predicting_55} \newline [2025]
& Computational mechanics 
& Constitutive law discovery
& Mechanistic \& Structure-aware
& Physically-guided neural networks & Physical constraints \\

\citeauthor{chen2025applying_65} \newline [2025] 
& Infectious disease immunology 
& Regulatory network modeling
& Mechanistic \& Structure-aware
& Logic networks + LM gap-filling & Logic network \\

\citeauthor{di2025brieflow_62} \newline [2025] 
& Functional genomics 
& Phenotypic screening analysis
& Data-driven \& Attribution-based
& Interpretable phenotypic clustering & ---\\

\citeauthor{gavriilidis2025apnet_39} \newline [2025]
& Immunology
& Pathway driver discovery
& Mechanistic \& Structure-aware
& Pathway-masked sparse network + SHAP & Pathway ontology\\

\citeauthor{hardstone2025extension_48} \newline [2025] 
& Stroke neuroscience 
& Lesion--function mapping
& Data-driven \& Attribution-based
& Voxel-based lesion mapping & ---\\

\citeauthor{hu2025automating_40} \newline [2025]
& Electrochemistry
& Catalyst discovery
& Data-driven \& Attribution-based
& Multi-agent literature mining + SHAP & ---\\

\citeauthor{kang2025temporal_60} \newline [2025] 
& Earth science (Remote sensing) 
& PDE discovery
& Mechanistic \& Structure-aware
& Sparse-regression PDE discovery & ---\\

\citeauthor{kuligowski2025interpretation_50} \newline [2025]
& Metabolomics
& Network-community model interpretation
& KG \& Ontology-driven
& Network-guided perturbation interpretation & Biological network\\

\citeauthor{libert2025mathematical_61} \newline [2025] 
& Aging biology 
& Aging biomarker discovery
& Data-driven \& Attribution-based
& Interpretable PLS + GWAS & ---\\

\citeauthor{lichtarge2025metabolink_54} \newline [2025] 
& Stem cell biology 
& Metabolic network discovery
& Data-driven \& Attribution-based
& PCA + graphical-lasso networks & ---\\

\citeauthor{martini2025switchtfi_59} \newline [2025] 
& Developmental biology 
& Regulatory network inference
& Mechanistic \& Structure-aware
& Regression-stump regulatory networks & Regulatory network \\

\citeauthor{ofer2025interfeat_68} \newline [2025] 
& Epidemiology 
& Disease risk factor discovery
& KG \& Ontology-driven
& KG + LM risk-factor discovery & KG \\

\citeauthor{wellawatte2025human_49} \newline [2025] 
& Chemical informatics 
& Structure--property hypothesis
& Data-driven \& Attribution-based
& Explainable ML + RAG LMs & ---\\

\citeauthor{zhang2025bioscientist_67} \newline [2025]
& Drug repurposing
& Drug--disease pathway discovery
& KG \& Ontology-driven
& Graph autoencoder + RL path traversal & KG\\

\citeauthor{zhang2025predicting_56} \newline [2025]$^\dagger$
& Environmental chemistry
& Ecotoxicity prediction
& Data-driven \& Attribution-based
& Attention GNN + Shapley alerts & ---\\


\citeauthor{sun2025explainable_101} \newline [2025]
& 2D materials
& Symmetry descriptor discovery
& Data-driven \& Attribution-based
& Explainable 2D-material prediction & ---\\

\citeauthor{baliyan2025machine_104} \newline [2025]
& Electrocatalysis
& Catalyst discovery
& Data-driven \& Attribution-based
& ML-guided synchrotron workflow & ---\\

\citeauthor{contino2025unveiling_108} \newline [2025]$^\dagger$
& Drug discovery
& Moiety discovery
& Data-driven \& Attribution-based
& Hierarchical Grad-CAM graph XAI & ---\\

\citeauthor{he2025sckan_112} \newline [2025]
& Single-cell genomics
& Gene discovery \& repurposing
& Data-driven \& Attribution-based
& Kolmogorov--Arnold gene discovery & ---\\

\citeauthor{xi2025a_90} \newline [2025]$^\dagger$
& Single-cell genomics
& Driver-regulator prioritization
& Mechanistic \& Structure-aware
& Mechanism-informed regulator prioritization & Gene regulatory network\\

\citeauthor{qian2025exploring_91} \newline [2025]
& Breast cancer
& Mechanism \& biomarker discovery
& Mechanistic \& Structure-aware
& Gene--pathway--compound network & Gene-pathway network\\

\citeauthor{iyer2025interpretable_98} \newline [2025]
& Electronic structure
& Descriptor discovery
& Mechanistic \& Structure-aware
& Symbolic-regression charge density & Many-body expansion\\
\end{longtable}
}

{\footnotesize
\rowcolors{1}{white}{gray!12}
\begin{longtable}{
 >{\centering\arraybackslash}m{0.1\linewidth} 
 >{\centering\arraybackslash}m{0.14\linewidth}
 >{\centering\arraybackslash}m{0.13\linewidth} 
 >{\centering\arraybackslash}m{0.15\linewidth}
 >{\raggedright\arraybackslash}m{0.23\linewidth}
 >{\centering\arraybackslash}m{0.1\linewidth}
}
\caption{Publications categorized under Hypothesis Validation ordered by year. $^\dagger$ indicates works where Hypothesis Validation is a secondary goal.}
\label{tab:hypothesis_validation} \\

\toprule
 & Domain & Task & Method  & Summary & Structure \\
\midrule
\endfirsthead

\toprule
& Domain & Task & Method  & Summary & Structure \\
\midrule
\endhead

\bottomrule
\endfoot

\citeauthor{etheredge2021decontextualized_1} \newline [2021]
& Evolutionary biology
& Phenotypic trait validation
& Data-driven \& Attribution-based
& Hierarchical latent interpretability (DHRL) & ---\\

\citeauthor{friederich2021scientific_3} \newline [2021] $^\dagger$
& Computational chemistry / Quantum optics
& Structure--property rule validation
& Data-driven \& Attribution-based
& Rules validated vs chemical principles & ---\\

\citeauthor{herath2021genetic_2} \newline [2021]$^\dagger$
& Hydrology
& Model structure validation
& Mechanistic \& Structure-aware
& GP structures vs hydrological theory & ---\\

\citeauthor{tang2021explainable_69} \newline [2021]$^\dagger$
& Cancer pharmacogenomics
& Pathway explanation validation
& Data-driven \& Attribution-based
& Pathway enrichment vs drug-response biology & Pathway \\

\citeauthor{greene2021new_70} \newline [2021]$^\dagger$
& Cancer immunology
& Biomarker validation
& Data-driven \& Attribution-based
& Biomarkers validated across datasets & ---\\

\citeauthor{carrieri2021explainable_74} \newline [2021]$^\dagger$
& Skin microbiome
& Microbiome signature validation
& Data-driven \& Attribution-based
& Signatures consistent with microbiome priors & ---\\

\citeauthor{schatz2021explaining_86} \newline [2021]
& Drug discovery
& Hypothesis fact-checking
& KG \& Ontology-driven
& KG-pattern hypothesis fact-checking & KG\\

\citeauthor{liu2021transynergy_89} \newline [2021]
& Cancer pharmacology
& Drug-combination synergy
& Mechanistic \& Structure-aware
& Mechanism-driven synergy network & Pathway network\\

\citeauthor{jin2021ecmarker_92} \newline [2021]$^\dagger$
& Gene expression
& Biomarker \& mechanism discovery
& Data-driven \& Attribution-based
& Biomarkers + learned gene network & ---\\

\citeauthor{ingolfsson2022machine_10} \newline [2022] $^\dagger$
& Structural biology
& Lipid fingerprint validation
& Mechanistic \& Structure-aware
& Lipid fingerprints vs membrane biology & Molecular hierarchy \\

\citeauthor{yang2022deep_84} \newline [2022]$^\dagger$
& Drug repurposing
& Mechanism-of-action path reasoning
& KG \& Ontology-driven
& Path-reasoning mechanism-of-action & Multilayer biological network\\

\citeauthor{gurbuz2022knowledge_85} \newline [2022]$^\dagger$
& Drug discovery
& Target--disease prediction
& KG \& Ontology-driven
& KG target--disease path prediction & KG\\

\citeauthor{mongia2022an_94} \newline [2022]
& Antibiotics
& Mechanism-of-action identification
& Data-driven \& Attribution-based
& Interpretable novel-MoA flagging & Curated substructures\\

\citeauthor{alam2023functional_20} \newline [2023]$^\dagger$
& Gene regulation
& Regulatory relationship validation
& Mechanistic \& Structure-aware
& Predicted relations vs GO and TF-deletion data & Known regulatory motifs\\

\citeauthor{cornelio2023combining_14} \newline [2023] $^\dagger$
& Classical mechanics / Physical chemistry
& Physical law validation
& Mechanistic \& Structure-aware
& Equations validated by theorem proving & Formal logic \\

\citeauthor{wu2023chemistry_79} \newline [2023]
& Cheminformatics
& Structure--activity validation
& Data-driven \& Attribution-based
& Substructure-masking vs SAR knowledge & ---\\

\citeauthor{ai2024active_21} \newline [2024] $^\dagger$
& Systems biology
& Gene function hypothesis testing
& Mechanistic \& Structure-aware
& Active-learning hypothesis elimination & Logic program \\

\citeauthor{hu2026enhancing_27} \newline [2024]$^\dagger$
& Drug discovery
& Path-based biological validation
& KG \& Ontology-driven
& Path visualization vs clinical evidence & KG \\

\citeauthor{kacprzyk2024shape_35} \newline [2024]$^\dagger$
& Physics (benchmark equations)
& Functional form validation
& Mechanistic \& Structure-aware
& Shape expressions vs physical constants & ---\\

\citeauthor{perez2024modeling_37} \newline [2024]
& Neuroscience
& Mechano\-transduction modeling
& Mechanistic \& Structure-aware
& ODE-constrained physics-informed NN & ODE constraints \\

\citeauthor{rodriguez2024physics_28} \newline [2024] $^\dagger$
& Quantum chemistry
& Energy functional validation
& Mechanistic \& Structure-aware
& Functional validated vs DFT benchmarks & Physical constraints \\

\citeauthor{seal2024pixels_23} \newline [2024]$^\dagger$
& Toxicology
& Toxicity mechanism validation
& Data-driven \& Attribution-based
& SHAP image-derived phenotype mapping & ---\\

\citeauthor{sharma2024whalelm_36} \newline [2024] $^\dagger$
& Animal communication
& Acoustic pattern validation
& Data-driven \& Attribution-based
& Ablation tests on coda and behavior prediction & ---\\

\citeauthor{sun2024interpretable_71} \newline [2024]$^\dagger$
& Electrocatalysis
& Descriptor--performance validation
& Data-driven \& Attribution-based
& SHAP vs catalytic structure--performance & ---\\

\citeauthor{proietti2024explainable_83} \newline [2024]
& Cheminformatics
& Molecular concept validation
& Mechanistic \& Structure-aware
& Concept-whitening GNN descriptors & Concept descriptors\\

\citeauthor{nunes2024drug_102} \newline [2024]
& Drug repurposing
& Hypothesis validation
& KG \& Ontology-driven
& Knowledge-infused hypothesis validation & KG \& Ontology\\

\citeauthor{zhang2024prompt_105} \newline [2024]
& Cancer drug discovery
& Synthetic-lethality explanation
& KG \& Ontology-driven
& Prompt-based synthetic-lethality explanations & KG\\

\citeauthor{teng2024interpretable_100} \newline [2024]
& Metal-organic frameworks
& Structure--property validation
& Data-driven \& Attribution-based
& SHAP feature ranking vs adsorption physics & ---\\

\citeauthor{ai2025boolean_42} \newline [2025] $^\dagger$
& Systems biology
& Gene function hypothesis testing
& Mechanistic \& Structure-aware
& Compression-guided active-learning validation & Logic program \\

\citeauthor{gavriilidis2025apnet_39} \newline [2025]$^\dagger$
& Immunology
& Pathway mechanism validation
& Mechanistic \& Structure-aware
& Pathway predictions vs immune signaling & Pathway ontology\\

\citeauthor{lee2025prediction_58} \newline [2025]
& Reproductive toxicology
& Toxicophore validation
& Data-driven \& Attribution-based
& Attention GCN subgraph validation & Toxicophore alerts\\

\citeauthor{libert2025mathematical_61} \newline [2025] $^\dagger$
& Aging biology
& Aging biomarker validation
& Data-driven \& Attribution-based
& Aging features validated via GWAS & ---\\

\citeauthor{luo2025deca_44} \newline [2025]
& Genomics / Chromatin biology
& Chromatin deconvolution
& Data-driven \& Attribution-based
& Attention-based chromatin deconvolution & ---\\

\citeauthor{nunesRewarding2025_57} \newline [2025]
& Drug repurposing
& Explanation-based hypothesis validation
& KG \& Ontology-driven
& RL path discovery + ontology enrichment & KG \& Ontology \\

\citeauthor{shao2025med_64} \newline [2025]
& Structural bioinformatics
& PPI interface validation
& Data-driven \& Attribution-based
& External-attention GNN attribution & ---\\

\citeauthor{strudwick2025autoxai4omics_41} \newline [2025]
& Bioinformatics (multi-domain)
& Omics feature validation
& Data-driven \& Attribution-based
& Automated ML + SHAP validation & ---\\

\citeauthor{taskin2026knowledge_51} \newline [2025]
& Theoretical physics
& Physical law recovery
& Mechanistic \& Structure-aware
& Physics-informed symbolic regression & Physical constraints \\

\citeauthor{wu2026machine_53} \newline [2025]
& Physical chemistry (Catalysis)
& Catalyst mechanism validation
& Data-driven \& Attribution-based
& Stacking ensemble + SHAP validation & ---\\

\citeauthor{yasrab2025decoding_63} \newline [2025]
& Cancer biology
& Cancer hallmark validation
& Data-driven \& Attribution-based
& MOFA multi-omics + LLM interpretation & ---\\

\citeauthor{zhang2025predicting_56} \newline [2025]
& Environmental chemistry
& Ecotoxicity mechanism validation
& Data-driven \& Attribution-based
& Shapley alerts vs ecotoxicology & ---\\

\citeauthor{zheng2025large_52} \newline [2025]
& Drug discovery
& Molecular property rule validation
& Data-driven \& Attribution-based
& LLM rule synthesis + validation & ---\\


\citeauthor{wang2025drug_116} \newline [2025]
& Cancer pharmacology
& Drug-response mechanism
& Data-driven \& Attribution-based
& Explainable GNN drug--gene mechanisms & ---\\

\citeauthor{kim2025expdrug_88} \newline [2025]$^\dagger$
& Drug repurposing
& Pathway-based repurposing
& KG \& Ontology-driven
& KG-coupled expression-pathway ranking & KG / pathway\\

\citeauthor{qian2025exploring_91} \newline [2025]$^\dagger$
& Breast cancer
& Mechanism \& biomarker discovery
& Mechanistic \& Structure-aware
& Gene--pathway--compound network & Gene-pathway network\\

\citeauthor{patel2025retrieve_95} \newline [2025]$^\dagger$
& Drug target discovery
& Target identification
& Data-driven \& Attribution-based
& Retrieval scoring + Shapley evidence & ---\\
\citeauthor{contino2025unveiling_108} \newline [2025]
& Drug discovery
& Target annotation validation
& Data-driven \& Attribution-based
& Grad-CAM moieties vs known targets & ---\\

\end{longtable}
}

{\footnotesize
\rowcolors{1}{white}{gray!12}
\begin{longtable}{
 >{\centering\arraybackslash}m{0.1\linewidth} 
 >{\centering\arraybackslash}m{0.14\linewidth}
 >{\centering\arraybackslash}m{0.13\linewidth} 
 >{\centering\arraybackslash}m{0.15\linewidth}
 >{\raggedright\arraybackslash}m{0.23\linewidth}
 >{\centering\arraybackslash}m{0.1\linewidth}
}
\caption{Publications categorized under Candidate Prioritization ordered by year. $^\dagger$ indicates works where Candidate Prioritization is a secondary goal.}
\label{tab:candidate_prioritization} \\

\toprule
 & Domain  & Task & Method  & Summary & Structure \\
\midrule
\endfirsthead

\toprule
& Domain & Task & Method  & Summary & Structure \\
\midrule
\endhead

\bottomrule
\endfoot
\citeauthor{dai2021attention_5} \newline [2021] 
& Glycobiology 
& Glycan function scoring
& Data-driven \& Attribution-based
& Attention-based functional scoring (glyBERT) & ---\\

\citeauthor{tang2021explainable_69} \newline [2021]
& Cancer pharmacogenomics
& Drug sensitivity prediction
& Data-driven \& Attribution-based
& Pathway-based drug-response ranking & Pathway \\

\citeauthor{mieth2021deepcombi_72} \newline [2021]$^\dagger$
& Statistical genetics
& SNP prioritization
& Data-driven \& Attribution-based
& Relevance-ranked SNPs & ---\\

\citeauthor{liu2021transynergy_89} \newline [2021]$^\dagger$
& Cancer pharmacology
& Drug-combination synergy
& Mechanistic \& Structure-aware
& Mechanism-driven synergy network & Pathway network\\

\citeauthor{mohapatra2022chemistry_7} \newline [2022]
& Glycobiology/ \newline Polymer Chemistry
& Macromolecule property scoring
& Data-driven \& Attribution-based
& Chemistry-informed GNN attribution & ---\\

\citeauthor{youn2022knowledge_9} \newline [2022] 
& Microbiology 
& Resistance gene ranking
& KG \& Ontology-driven
& KG link prediction + path ranking &KG \\

\citeauthor{yang2022deep_84} \newline [2022]
& Drug repurposing
& Mechanism-of-action path reasoning
& KG \& Ontology-driven
& Path-reasoning mechanism-of-action & Multilayer biological network\\

\citeauthor{gurbuz2022knowledge_85} \newline [2022]
& Drug discovery
& Target--disease prediction
& KG \& Ontology-driven
& KG target--disease path prediction & KG\\

\citeauthor{xu2022interpretable_87} \newline [2022]$^\dagger$
& Alzheimer's disease
& Pathobiology \& repurposing
& KG \& Ontology-driven
& Network-topology GWAS translation & Multi-omics network\\

\citeauthor{wang2023knowledge_11} \newline [2023]$^\dagger$
& Cancer genomics 
& KG function ranking
& KG \& Ontology-driven
& GO-fingerprint gene-panel scoring & GO network \\

\citeauthor{waury2023deciphering_15} \newline [2023] 
& Neurology 
& Biomarker scoring
& Data-driven \& Attribution-based
& Interpretable sequence-feature scoring & ---\\

\citeauthor{ma2023kgml_81} \newline [2023]
& Drug repurposing
& Drug--disease treatment ranking
& KG \& Ontology-driven
& KG-ML drug--disease ranking & KG \\

\citeauthor{stork2023explainable_78} \newline [2023]
& Drug repurposing
& Drug--disease candidate ranking
& KG \& Ontology-driven
& RL KG explanatory-path traversal & KG \\

\citeauthor{tao2023discovery_103} \newline [2023]
& Polymer science
& High-throughput discovery
& Data-driven \& Attribution-based
& Explainable HTS polyimide discovery & ---\\

\citeauthor{wei2023total_106} \newline [2023]
& Network medicine
& Drug-target discovery
& Mechanistic \& Structure-aware
& Network-controllability drug targets & Cellular network\\

\citeauthor{narganescarln2023a_110} \newline [2023]
& Therapeutic targets
& Target prioritization
& Data-driven \& Attribution-based
& Publication-wide association targeting & ---\\

\citeauthor{urban2023precious1gpt_115} \newline [2023]
& Aging biology
& Therapeutic-target discovery
& Data-driven \& Attribution-based
& Multimodal aging-clock targets & ---\\

\citeauthor{fujii2023discovery_97} \newline [2023]
& Solid-state ionics
& Materials discovery
& Data-driven \& Attribution-based
& Defect-chemistry interpretable ML & ---\\

\citeauthor{chen2023md_99} \newline [2023]
& Cheminformatics / materials
& Property \& material discovery
& Mechanistic \& Structure-aware
& Mechanism-data-driven GNN & Theoretical mechanism model\\

\citeauthor{bradshaw2024hypothesis_24} \newline [2024]$^\dagger$
& Rare disease genetics
& Candidate gene--phenotype pairs
& KG \& Ontology-driven
& Ontology clustering of gene--phenotype pairs & Ontology \& Network\\

\citeauthor{geraci2024machine_26} \newline [2024]$^\dagger$
& Neurodegenerative disease 
& Patient stratification / target ranking
& KG \& Ontology-driven
& Network target ranking & Biological network \\

\citeauthor{hu2026enhancing_27} \newline [2024] 
& Drug discovery 
& Drug candidate ranking
& KG \& Ontology-driven
& Path-based GNN attribution & KG \\

\citeauthor{seal2024insights_34} \newline [2024]
& Drug discovery
& Cardiotoxicity risk flagging
& Data-driven \& Attribution-based
& RF classifiers + mined structural alerts & ---\\

\citeauthor{wu2024towards_31} \newline [2024] 
& Metabolic engineering 
& Metabolic target ranking
& Mechanistic \& Structure-aware
& FBA + ML SHAP target ranking & FBA model \\

\citeauthor{sun2024interpretable_71} \newline [2024]
& Electrocatalysis
& Catalyst screening
& Data-driven \& Attribution-based
& DFT screening + SHAP descriptors & ---\\

\citeauthor{huang2024foundation_80} \newline [2024]
& Drug repurposing
& Zero-shot drug ranking
& KG \& Ontology-driven
& Graph foundation model KG rationales & KG \\

\citeauthor{estebanmedina2024the_109} \newline [2024]
& Retinitis pigmentosa
& Therapeutic-target discovery
& Mechanistic \& Structure-aware
& Mechanistic systems-biology + ML & Mechanistic signaling model\\

\citeauthor{yang2024a_113} \newline [2024]
& Pain pharmacology
& Candidate-drug identification
& Data-driven \& Attribution-based
& Grad-CAM over ligand images & ---\\

\citeauthor{papp2024network_114} \newline [2024]
& Cancer pharmacology
& Combination \& biomarker discovery
& Mechanistic \& Structure-aware
& Network cancer-cell avatars & Signaling network\\

\citeauthor{wong2024discovery_93} \newline [2024]$^\dagger$
& Antibiotics
& Structural-class discovery
& Data-driven \& Attribution-based
& Explainable GNN antibiotic class & ---\\

\citeauthor{pelletier2024explainable_76} \newline [2025]$^\dagger$
& Biomedicine (cardiology)
& Therapeutic recommendation
& KG \& Ontology-driven
& RAG-LLM therapeutic recommendation & KG \\

\citeauthor{hu2025automating_40} \newline [2025]$^\dagger$
& Electrochemistry
& Catalyst candidate ranking
& Data-driven \& Attribution-based
& Multi-agent catalyst recommendation & ---\\

\citeauthor{radford2025_66} \newline [2025]$^\dagger$
& Pharmaceutical formulation
& Formulation optimization
& Data-driven \& Attribution-based
& Bayesian multi-objective + SHAP & ---\\

\citeauthor{strudwick2025autoxai4omics_41} \newline [2025]$^\dagger$
& Bioinformatics (multi-domain) 
& Feature-based candidate ranking
& Data-driven \& Attribution-based
& SHAP biomarker prioritization & ---\\

\citeauthor{xie20252_46} \newline [2025] 
& Drug discovery 
& Receptor ligand scoring
& Data-driven \& Attribution-based
& GCN--Transformer attention (CB2former) & ---\\

\citeauthor{zhang2025bioscientist_67} \newline [2025]$^\dagger$
& Drug repurposing
& Drug candidate ranking
& KG \& Ontology-driven
& Graph autoencoder + RL candidate ranking & KG \\


\citeauthor{he2025sckan_112} \newline [2025]$^\dagger$
& Single-cell genomics
& Gene discovery \& repurposing
& Data-driven \& Attribution-based
& Kolmogorov--Arnold gene discovery & ---\\

\citeauthor{kim2025expdrug_88} \newline [2025]
& Drug repurposing
& Pathway-based repurposing
& KG \& Ontology-driven
& KG-coupled expression-pathway ranking & KG / pathway\\

\citeauthor{xi2025a_90} \newline [2025]
& Single-cell genomics
& Driver-regulator prioritization
& Mechanistic \& Structure-aware
& Mechanism-informed regulator prioritization & Gene regulatory network\\

\citeauthor{patel2025retrieve_95} \newline [2025]
& Drug target discovery
& Target identification
& Data-driven \& Attribution-based
& Retrieval scoring + Shapley evidence & ---\\
\end{longtable}
}

{\footnotesize
\rowcolors{1}{white}{gray!12}
\begin{longtable}{
 >{\centering\arraybackslash}m{0.1\linewidth} 
 >{\centering\arraybackslash}m{0.14\linewidth}
 >{\centering\arraybackslash}m{0.13\linewidth} 
 >{\centering\arraybackslash}m{0.15\linewidth}
 >{\raggedright\arraybackslash}m{0.23\linewidth}
 >{\centering\arraybackslash}m{0.1\linewidth}
}
\caption{Publications categorized under Experimental Design ordered by year. $^\dagger$ indicates works where Experimental Design is a secondary goal.}
\label{tab:experimental_design} \\

\toprule
 & Domain & Task & Method  & Summary & Structure \\
\midrule
\endfirsthead
\toprule
& Domain & Task & Method  & Summary & Structure \\
\midrule
\endhead
\bottomrule
\endfoot

\citeauthor{etheredge2021decontextualized_1} \newline [2021]$^\dagger$
& Evolutionary biology
& Virtual experiments
& Data-driven \& Attribution-based
& Latent-space virtual evolution & ---\\

\citeauthor{jung2023machine_96} \newline [2023]$^\dagger$
& Molecular self-organization
& Mechanism discovery
& Mechanistic \& Structure-aware
& Path sampling + symbolic regression & Transition path theory\\

\citeauthor{ai2024active_21} \newline [2024] 
& Systems biology
& Experiment selection
& Mechanistic \& Structure-aware
& Boolean-logic active experiment selection & Logic program \\

\citeauthor{ai2025boolean_42} \newline [2025] 
& Systems biology
& Experiment selection
& Mechanistic \& Structure-aware
& Compression-based active learning & Logic program \\

\citeauthor{campos2025simple_38} \newline [2025] 
& Marine microbiology
& Growth condition optimization
& Data-driven \& Attribution-based
& Gaussian-process Bayesian active learning & ---\\

\citeauthor{desai2025autoscilab_82} \newline [2025]
& Nanophotonics
& Autonomous experiment selection
& Mechanistic \& Structure-aware
& Self-driving lab with equation learner & Physical constraints\\

\citeauthor{chen2025applying_65} \newline [2025]$^\dagger$
& Infectious disease immunology
& Perturbation selection
& Mechanistic \& Structure-aware
& Model-pool perturbation selection & Logic network\\

\citeauthor{radford2025_66} \newline [2025]
& Pharmaceutical formulation
& Formulation experiment selection
& Data-driven \& Attribution-based
& Bayesian acquisition experiment selection & ---\\


\end{longtable}
}

\end{document}